\documentclass{article}
\usepackage{microtype}
\usepackage{graphicx}
\usepackage{booktabs}
\usepackage{hyperref}

\usepackage[preprint]{icml2027}
\usepackage[T1]{fontenc}
\usepackage{amsmath,amssymb,amsthm}
\usepackage{colortbl}
\definecolor{primary}{HTML}{D62839}
\definecolor{ink}{HTML}{111318}
\definecolor{slate}{HTML}{535E6D}
\definecolor{refblue}{HTML}{476DC1}
\definecolor{sky}{HTML}{9AC3EC}
\definecolor{muted}{HTML}{D8DFE9}
\definecolor{pale}{HTML}{F0F5FF}
\definecolor{rose}{HTML}{FFF1E9}
\definecolor{pink}{HTML}{FDB8B7}
\definecolor{accent}{HTML}{985319}
\definecolor{cit}{rgb}{.17,.43,.70}
\definecolor{firstplace}{HTML}{F5CBCD}
\definecolor{secondplace}{HTML}{FFF3E0}
\definecolor{bluewash}{HTML}{EDF5FE}
\definecolor{teal}{HTML}{31859C}
\definecolor{lagoon}{HTML}{0E8FA0}
\definecolor{leaf}{HTML}{93B52E}
\definecolor{lime}{HTML}{60A060}
\definecolor{indigo}{HTML}{4C51BF}
\definecolor{amber}{HTML}{D9961E}
\definecolor{lineBlue}{HTML}{738FE1}
\definecolor{lineRed}{HTML}{DF535D}
\definecolor{lineGreen}{HTML}{478950}
\definecolor{offblack}{HTML}{25282D}
\definecolor{greyRule}{HTML}{C9CED2}
\newcommand{\firstscore}[1]{\cellcolor{firstplace}\textcolor{black}{#1}}
\newcommand{\secondscore}[1]{\cellcolor{secondplace}\textcolor{black}{#1}}
\newcommand{\rankkey}{\mbox{\begingroup\setlength{\fboxsep}{1.2pt}\colorbox{firstplace}{first} and \colorbox{secondplace}{second}\endgroup}}
\newcommand{\tableface}{\normalfont\rmfamily\fontsize{7.2}{9.3}\selectfont\color{black}}
\hypersetup{pdfsubject={Robot manipulation through skill and program reuse},linkcolor=cit,citecolor=cit,urlcolor=cit}
\newcommand{\ours}{Instant-RUA}
\newcommand{\faststar}{\mbox{Fast-RUA$^{\star}$}}
\newcommand{\df}{DFlash2}
\newcommand{\ct}{\ensuremath{\times}}

\newcommand{\na}{\textemdash}

\newcommand{\pair}[2]{#1\,$\to$\,#2}
\newcommand{\Total}{368}
\newcommand{\Solved}{353}
\newcommand{\FastCachedSolved}{304}
\newcommand{\Joint}{301}
\newcommand{\Up}{52}
\newcommand{\Down}{3}
\newcommand{\Neither}{12}
\newcommand{\TaskCount}{89}
\newcommand{\Pooled}{8.44}

\newcommand{\AllRatio}{6.23}
\newcommand{\FewerSteps}{17.37}
\newcommand{\PointGain}{13.32}
\newcommand{\BaseCost}{131.58}
\newcommand{\NewCost}{21.11}
\newcommand{\SpeedCI}{[6.21, 11.80]}

\newcommand{\PpCI}{[5.2, 22.0]}

\newcommand{\SolvedPct}{95.9}
\newcommand{\BasePct}{82.6}
\newcommand{\LeftTime}{55.16}
\newcommand{\LeftStep}{185.3}
\newcommand{\LeftCalls}{7.62}
\newcommand{\LeftReq}{46.39}

\newcommand{\RightTime}{6.53}
\newcommand{\RightStep}{153.1}
\newcommand{\RightCalls}{0.45}
\newcommand{\RightReq}{2.84}

\newcommand{\FastARSolved}{307}
\newcommand{\FastARJoint}{304}
\newcommand{\FastARSpeed}{16.92}

\newcommand{\Warm}{6.16}

\newcommand{\Faster}{280}
\newcommand{\LessMotion}{241}
\newcommand{\Recover}{20}

\newcommand{\RequestGain}{89.5}

\newcommand{\NewFail}{15}

\newcommand{\NoLLM}{2.38\ct{}}

\newcommand{\Paced}{5.53\ct{}}
\newcommand{\Half}{6.26\ct{}}
\newcommand{\Quarter}{4.63\ct{}}
\newcommand{\AuditedStates}{957}
\newcommand{\AuditedPairs}{957}
\newcommand{\UniqueWords}{63}

\newcommand{\TrainB}{5.34}
\newcommand{\TrainC}{9.39}
\newcommand{\TrainAll}{23.42}
\newcommand{\Amortize}{696}
\newcommand{\CostParity}{307}
\newcommand{\CostFive}{6,489}

\newcommand{\AmortGoal}{7,514}

\newcommand{\ConfirmSpeed}{6.14\ct{}}

\newcommand{\ConfirmAll}{2.48\ct{}}

\newcommand{\StrictN}{304}
\newcommand{\StrictSolved}{293}
\newcommand{\StrictFastCached}{248}
\newcommand{\StrictJoint}{245}

\newcommand{\StrictSpeed}{8.74\ct{}}

\newcommand{\SingleDrop}{[7.97, 9.29]}
\newcommand{\WinDropPP}{5.95}

\newcommand{\ShortBoth}{230}

\newcommand{\StepsAudited}{240,910}

\newcommand{\ReleaseStepPct}{3.89}
\newcommand{\ReleaseInt}{[3.25, 4.52]}

\newcommand{\FailureShare}{71.2}

\icmltitlerunning{Instant-RUA: Less Reasoning through Skill and Program Reuse}
\newif\ifsupplement
\let\icmlsection\section
\let\icmlsubsection\subsection
\newcommand{\mainheading}[1]{\icmlsection{#1}%
  \ifsupplement\pdfbookmark[1]{\thesection. #1}{topic.\thesection}%
  \else\pdfbookmark[0]{\thesection. #1}{topic.\thesection}\fi}
\newcommand{\partheading}[1]{\icmlsubsection{#1}%
  \ifsupplement\pdfbookmark[2]{\thesubsection. #1}{part.\thesubsection}%
  \else\pdfbookmark[1]{\thesubsection. #1}{part.\thesubsection}\fi}
\makeatletter
\renewcommand{\section}{\@ifstar{\icmlsection*}{\mainheading}}
\renewcommand{\subsection}{\@ifstar{\icmlsubsection*}{\partheading}}
\makeatother
\icmlsetsymbol{equal}{*}
\icmlsetsymbol{corresponding}{\ensuremath{\dagger}}
\newcommand{\paperauthors}{%
\begin{icmlauthorlist}
\fontsize{9}{12}\selectfont
\makebox[.815\linewidth][s]{%
\icmlauthor{Kangjie Chen}{xpeng,equal}\hfill
\icmlauthor{Xiangyu Li}{xpeng,equal}\hfill
\icmlauthor{Boyi Sun}{ucas}\hfill
\icmlauthor{Wenxuan Zeng}{thu}\hfill
\icmlauthor{Choo Sin Wai}{thu}\hfill
\icmlauthor{Dake Zhong}{thu}}\\[2pt]
\makebox[.785\linewidth][s]{%
\icmlauthor{Puyi Wang}{cuhk}\hfill
\icmlauthor{Jinlong Wang}{pku}\hfill
\icmlauthor{Dongbin Zhang}{xpeng}\hfill
\icmlauthor{Yu Zhang}{xpeng}\hfill
\icmlauthor{Xianming Liu}{xpeng}\hfill
\icmlauthor{Boyang Wang}{xpeng,corresponding}}\\[3pt]
{\fontsize{8.5}{11}\selectfont\textsuperscript{1}XPENG\qquad
\textsuperscript{2}UCAS\qquad
\textsuperscript{3}THU\qquad
\textsuperscript{4}CUHK\qquad
\textsuperscript{5}PKU}
\end{icmlauthorlist}}
\makeatletter
\newcommand{\authorcredit}{%
  \global\icml@noticeprintedtrue
  \begingroup
  \let\thefootnote\relax
  \footnotetext{\hspace*{-\footnotesep}%
    \begin{tabular}[t]{@{}c@{\hspace{.35em}}l@{}}
      \textsuperscript{*}&Equal contribution.\\
      \textsuperscript{\ensuremath{\dagger}}&Corresponding author.
    \end{tabular}}%
  \endgroup}
\makeatother

\begin{document}

\twocolumn[
\icmltitle{Instant-RUA: Less Reasoning through Skill and Program Reuse}
\vspace{-9pt}
\paperauthors
\icmlkeywords{robot manipulation, program reuse, online memory, language agents}
\vskip 0.045in
\begin{minipage}{\textwidth}
\centering
\resizebox{\linewidth}{!}{\includegraphics[width=483.6943pt,height=184.94194pt]{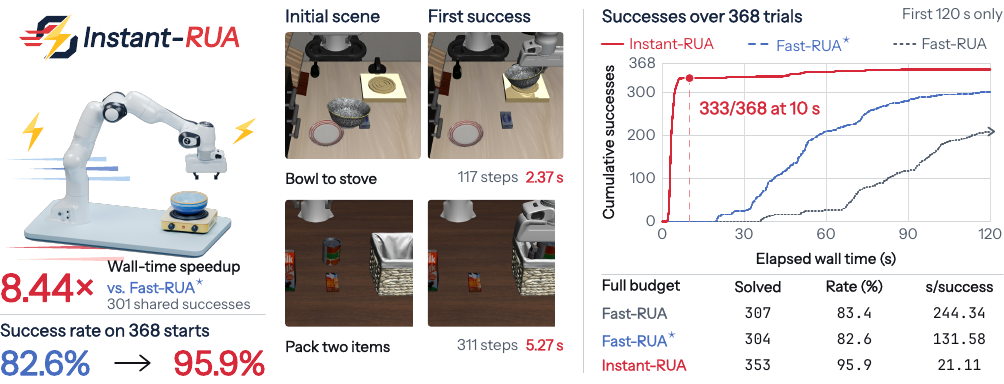}\unskip}
\captionsetup{hypcap=false}
\captionof{figure}{\textbf{From faster reasoning to less reasoning.} Across six suites, \ours{} raises success from \textbf{\BasePct\% to \SolvedPct\%} over \faststar{} (\df{} and prefix caching) on \Total{} starts and runs \textbf{\Pooled\ct{} faster} on \Joint{} shared successes. Against autoregressive Fast-RUA, success rises from 83.4\% to \SolvedPct\%, with a \textbf{\FastARSpeed\ct{} speedup} on \FastARJoint{} shared successes.}
\label{fig:example}
\end{minipage}
\vskip .04in
]
\authorcredit
\begin{abstract}
Robot-use agents (RUAs) reduce latency through speculative decoding or by overlapping inference with motion. Yet they may still plan the same task from scratch each time. \mbox{\ours{}} shifts the focus \emph{from \mbox{faster reasoning} to \mbox{less reasoning}}. It reuses successful programs by aligning each contact independently and calls a language model when transfer or local repair fails. With a fixed library and geometric skills, it achieves \mbox{\textbf{4.81\ct{}--19.02\ct{}}} speedups over \faststar{} across six simulation suites (\textbf{\Pooled\ct{}} pooled) and raises success from \mbox{\textbf{\BasePct\%} to \textbf{\SolvedPct\%}}. On LIBERO, it delivers \textbf{2.70\ct{}--32.14\ct{}} speedups over nine RUA baselines while maintaining task success comparable to the state of the art. In a separate test, the robot builds its library online. Including first visits, it achieves a \textbf{3.70\ct{}} speedup over \faststar{} with only a slight drop in success from \mbox{\textbf{95.8\%} to \textbf{95.1\%}}. Speedups use wall time on shared successes. We will release our code at \href{https://github.com/chenkangjie1123/Instant-RUA}{\mbox{\small https://github.com/chenkangjie1123/Instant-RUA}}.
\end{abstract}

\section{Introduction}
\label{sec:intro}

Robot-use agents rely on a language model to turn instructions into actions. The model can inspect the outcome of a motion and revise its plan before the robot continues. This feedback helps the robot recover from mistakes, but each request can leave it waiting for the next command.

Fast-RUA shortens that wait through speculative decoding \citep{fastrua}. Other agents anticipate the next command while the robot moves \citep{asyncrua}. Both strategies reduce the delay per call. Yet even a fast model may repeatedly solve the same planning problem. On a return visit, the robot can draw on a previous success to reduce the number of calls.

The commands from a successful execution encode both \emph{what to do} and \emph{where to act}. Moving an object can change the grasp target while leaving the release target and the action order intact. Replaying the old motions risks missing the grasp. Replanning from scratch asks the model to reconstruct a sequence the robot already knows.

\paragraph{From faster reasoning to less reasoning.}
Separating \emph{what to do} from \emph{where to act} gives the robot a third option. \ours{} preserves the decisions that led to success as an executable program and uses a fresh observation to update its spatial targets. When these updates suffice, the robot can complete the task without a single model call.

The challenge, however, is to determine which motions should change together. To this end, we infer the intended contacts from the stored commands and match the local scene around each contact on the next visit. Each contact anchors a group of motions that shift together. This allows different groups to follow different objects while preserving the original action order.

Even with accurate alignment, a motion can fail on contact. Such a failure can disturb the scene and leave fewer actions for recovery. \ours{} therefore uses visual evidence to decide \emph{whether to begin} a program and execution feedback to decide \emph{whether to continue}.

In summary, we make three contributions.
\begin{enumerate}
\setlength{\itemsep}{3pt}\setlength{\parskip}{0pt}

\item \textbf{Executable memory across episodes.}
We compile successful executions, including recovery actions, into reusable programs. The \emph{prepared} controller combines a fixed library with geometric skills. The \emph{online} controller starts with an empty library and stores its own successes without updating the model.

\item \textbf{Contact-aligned program transfer.}
We use spatial proximity and command order to associate waypoints with contacts. Matching each contact independently lets the robot adapt to relative object motion that no single translation can capture.

\item \textbf{Selective reasoning with closed-loop recovery.}
The prepared controller uses predicted utility to decide whether to execute a transfer or call the model. During execution, both controllers use motion and grip feedback to repair errors locally or let the model take over without resetting the scene or the action budget.

\end{enumerate}

\section{Related Work}
\label{sec:related}

\paragraph{Reducing latency within an episode.}
Fast-RUA trains agents to reason concisely \citep{fastrua} and accelerates generation with speculative decoding \citep{fastrepo,speculative,dflash,dflash2}. Other agents overlap inference with motion or tool preparation \citep{asyncrua,specrua}. Programs and spatial objectives let one model call guide multiple actions \citep{codeaspolicies,voxposer}, while action queues and local controllers reduce subsequent calls \citep{flashrua,atomharness}. Yet the agent may still generate the same plan on every visit.

\paragraph{Reusing decisions across episodes.}
Visual retrieval lets robots reuse actions or entire interactions \citep{vinn,mt3}, while Robota-RSI builds skills for a model to invoke \citep{robotarsi}. When objects move independently, however, a stored motion sequence must adapt to their new positions. MimicGen transforms object-relative trajectory segments \citep{mimicgen}, and DITTO blends transformations across objects \citep{ditto}. \ours{} infers contacts from successful programs and aligns each contact independently. The robot can then skip the initial planning call and use motion and grip feedback to decide whether to continue, repair a motion locally, or return control to the model.
\section{Method}
\label{sec:method}

\begin{figure*}[t]
\centering
\includegraphics[width=483.6943pt,height=193.47772pt]{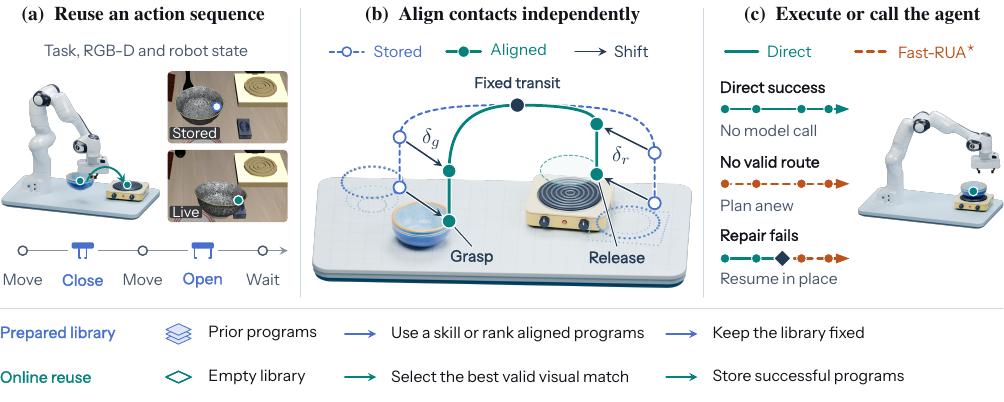}
\caption{\textbf{From a successful program to a new execution.} (a) Recorded RGB crops show the same region on two visits. (b) Each contact shifts independently while distant transit targets stay fixed. (c) The agent can plan from the start or resume after a failed repair. The Panda poses, work surface and paths are schematic. Robot meshes come from robosuite \citep{robosuite}.}
\label{fig:method}
\end{figure*}

Given an instruction and a fresh observation, \ours{} decides whether to act directly or request a plan (Figure~\ref{fig:method}). Both routes share a motion and gripper interface, so the agent can resume where direct execution stops.

\subsection{Representing a Successful Execution}

\paragraph{What a program retains.}
We discard dry runs and compile the executed calls, including any recovery. A program $P$ records the instruction, motion targets, wrist orientations, gripper commands and waits. We check that its calls account for every control step.

\paragraph{Where the scene enters.}
We infer contact anchors from commands. The targets preceding gripper closure and opening mark grasp and release. Pushes use the first low waypoint and the final target. We merge nearby consecutive anchors and attach local views from the initial observation.

\paragraph{Prepared library.}
The prepared controller draws on a fixed library of demonstrations and successful training executions. It first checks whether a task-specific geometric skill fits the instruction and observed geometry (Appendix~\ref{app:externalcontrol}). A valid skill bypasses retrieval. Otherwise, the controller evaluates aligned programs using a learned estimate of execution utility.

\paragraph{Online reuse.}
The online controller starts with $\mathcal M_1=\varnothing$ and uses the best valid match in its own history. It omits the skills, learned selector and path shortening. If no program matches, \faststar{} plans from the initial state. The environment grades visit $t$ before we update the library.
\begin{equation}
\mathcal M_{t+1}=\begin{cases}
\mathcal M_t\cup\{P_t\} & \text{on a compilable success},\\
\mathcal M_t & \text{otherwise}.
\end{cases}
\end{equation}
Only subsequent visits can use $P_t$. The update changes the available programs and leaves the model weights fixed.

\subsection{Aligning Contacts Independently}

\paragraph{Why local alignment matters.}
Let $\delta_g$ and $\delta_r$ be the displacements required at two contacts. By the triangle inequality, any common translation leaves at least one residual of magnitude $\|\delta_g-\delta_r\|_2/2$ or greater. We therefore estimate a separate displacement for each contact and restrict its influence to nearby motions.

\paragraph{Locating the contacts.}
We retrieve programs with the same normalized instruction. Each anchor has a local appearance patch in the camera image and a metric patch in a top-down view. We construct the latter from calibrated depth by masking the arm and retaining the highest surface per cell. Each view gives a candidate transfer through scene filtering and local correlation. For image matches we back-project onto the recorded contact plane. We reject transfers with an unmatched grasp (Appendix~\ref{app:controller}).

\paragraph{Assigning motion targets.}
Let $x_i$ be the planar target at call $i$, and let $\mathcal A$ index matched contacts. Since a motion can revisit a region, we use both distance and call order to select its anchor $j_i$. We apply the displacement only within radius $\rho_f$ for view $f$.
\begin{align}
 j_i &= \arg\min_{j\in\mathcal A}
 \big(\|x_i-x_j\|_2+\lambda |i-j|\big),\label{eq:assign}\\
 x'_i&=x_i+\delta_{j_i}
 \mathbf{1}\{\|x_i-x_{j_i}\|_2<\rho_f\}.\label{eq:shift}
\end{align}
This preserves height, wrist orientation and distant transit targets. To characterize relative motion, we measure the largest deviation from the mean displacement $\bar\delta$.
\[
D_{\rm max}=\max_{j\in\mathcal A}\|\delta_j-\bar\delta\|_2.
\]
We use this measure only to analyze transfer errors.

\subsection{Deciding When to Call the Agent}

\paragraph{Before motion.}
Unless a skill already supplies a solution, the controller compares the set $\mathcal C$ of valid transfers. When no transfer is valid, the agent plans from scratch. Otherwise the controller ranks the candidates and selects
\[
 a^\star=\arg\max_{a\in\mathcal C}s(a),\qquad
 s(a)=\begin{cases}
 \hat u(a)&\text{prepared},\\
 r_f(a)&\text{online}.
 \end{cases}
\]
The visual score $r_f$ favors strong local matches, similar scenes and short programs in view $f$. Online reuse executes the best valid match. The prepared controller also considers a shorter path for the best match in each view (Appendix~\ref{app:retime}) and predicts the execution utility $\hat u$ for~each~candidate.

\paragraph{Learning when to defer.}
We evaluate alternative programs from identical training states without language assistance. Each candidate $a$ receives a utility based on success $Y_a$, steps $K_a$ and time $T_a$.
\begin{equation}
u_a=Y_a-\alpha K_a/H-\beta\min(T_a/T_c,1).
\label{eq:reward}
\end{equation}
Here $H$ is the task horizon and $T_c$ caps the time penalty. Positive weights with $\alpha+\beta<1$ rank every observed success above every failure. Predictions can reverse that order.

We fit extremely randomized trees \citep{extratrees} to predict $u_a$ from visual matches, contact shifts, path geometry, instruction features and the shortening decision. We add the shortest compilable success from each fitting state, when available, and freeze the library and selector. We run $a^\star$ only when $\hat u(a^\star)>\tau$. Otherwise the agent plans from the original scene.

\paragraph{During motion.}
A visually convincing match can still fail on contact. Both controllers monitor reachability, motion error and grip as the program runs. Local repair can adjust an approach angle or tolerate early contact when the next action permits it. A missed grasp or persistent obstruction interrupts the program.

The language agent receives fresh views, the gripper state and a description of the attempt. It continues from the current scene with the remaining action budget. The selector estimates the utility of unaided execution, so its score excludes the cost of recovering from that state.

\section{Experiments}
\label{sec:eval}
\subsection{Experimental Setup}

We evaluate the prepared controller across six suites and online reuse across repeated visits. Each setting has its own paired Fast-RUA controls (Table~\ref{tab:overall}).

\paragraph{Two references, one language model.}
Fast-RUA runs the released text agent, tools and Fast-RUA-27B-RL weights with autoregressive decoding. \faststar{} uses the release defaults of \df{} verification and within-episode prefix caching. It is our principal reference because both variants of \ours{} call this same service. All three use greedy decoding and BF16 weights. We use a local implementation that differs from upstream vLLM. On 16 ZW810E accelerators, up to 15 policy workers share one SAM3 service and CPU simulation resources. We randomize the order of methods on the same device for each start.

\paragraph{Prepared library.}
We evaluate 40 LIBERO tasks \citep{libero} and 24 LIBERO-PRO variants \citep{liberopro} at three placements each. We add two starts each for 16 LIBERO-90 tasks, and 16 starts each for four robosuite \citep{robosuite}, three MimicGen \citep{mimicgen} and two Meta-World \citep{metaworld} tasks. We use separate adapters for these groups because their interfaces differ, even when they share simulators or robot platforms.

\paragraph{Online reuse.}
We run a separate experiment on 24 task variants with six new placements each. We initialize a separate memory per variant and charge every visit, including the first. Section~\ref{sec:online} reports these streams separately because their task mix and available information differ from the six-suite study.

\paragraph{What each controller sees.}
All agents start with the same views, instruction and, on LIBERO, task ID. None receives a video. Direct controllers use calibrated RGB-D and a simulator-provided robot mask. Adapters may use instruction patterns, object dimensions and visible goal cues. They cannot read task IDs, reset IDs, target masks, object poses or success predicates to choose actions. We count the first success signal from the simulator, even before the robot releases its grasp.

\paragraph{Development and separation.}
For LIBERO and PRO we withhold eight base tasks and their four variants. The other 52 keys provide demonstrations, 260 fitting starts with 1,313 executable candidates and 156 validation starts. These placements are disjoint from evaluation within each task. We freeze the full controller before confirmation at placements 23 and 24. We verify states and both raw and encoded camera views across agents, then replay each action stream (Appendix~\ref{app:data}).

\paragraph{What the clock measures.}
Elapsed time runs from session setup to return, including reset, observation, program lookup, model requests, motion, recovery and recording. Online trials also pay for memory reads and writes. We exclude server startup, shared warm-up and offline preparation. Appendix~\ref{app:clock} charges collection separately. Simulation runs without real-time pacing, so these seconds measure elapsed computation and execution on this host. We give all agents the same horizon, 60 turns and a soft 1,800\,s budget checked before requests. Gateway downtime can extend the budget by up to another 1,800\,s. We count this extra time in full.

\begin{table*}[!t]
\centering
\caption{\textbf{Main results in two settings.} Fast and Fast$^\star$ denote Fast-RUA and \faststar{}. Cost divides all seconds, including failures, by successes. Time, steps and calls use the \textit{J} starts solved by both Fast$^\star$ and the controller in that panel. Ratios divide Fast$^\star$ by ours. Savings subtract ours from Fast$^\star$. Bold and underline indicate \rankkey{}. \textdagger{}~Higher success and at least 5\ct{} faster. \textdaggerdbl{}~Panel (a) includes the confirmation starts.}
\label{tab:overall}
\begingroup\tableface\fontsize{7.95}{9.5}\selectfont
\setlength{\tabcolsep}{1.48pt}\renewcommand{\arraystretch}{1.086}
\setlength{\aboverulesep}{1.18pt}\setlength{\belowrulesep}{1.18pt}
\setlength{\cmidrulekern}{1.91pt}
\begin{tabular*}{\linewidth}{@{\extracolsep{\fill}}lc ccc cccc cccc cc@{}}
\toprule
 & \multicolumn{4}{c}{Successes on all starts $\uparrow$} & \multicolumn{4}{c}{Cost per success (s) $\downarrow$} & \multicolumn{4}{c}{Mean wall time (s) $\downarrow$} & \multicolumn{2}{c}{Mean saved}\\
\cmidrule(lr){2-5}\cmidrule(lr){6-9}\cmidrule(lr){10-13}\cmidrule(l){14-15}
\textbf{Environment} & \textit{N} & Fast & Fast$^\star$ & Ours & Fast & Fast$^\star$ & Ours & Ratio & \textit{J} & Fast$^\star$ & Ours & Ratio & Steps & Calls\\
\midrule
\multicolumn{15}{@{}l@{}}{\rlap{\makebox[\dimexpr\linewidth-2pt\relax][l]{\textbf{(a) Prepared library}\quad 368 starts in six suites. External suites use skills and recovery alone.\hfill Fast$^\star$ to ours\quad\textbf{\BasePct\% $\rightarrow$ \SolvedPct\%}}}}\\
\smash{\rlap{\color{bluewash}\rule[-3.17pt]{\linewidth}{10.35pt}}}\textbf{All six groups} & \Total{} & \secondscore{\underline{307}} & 304 & \firstscore{\textbf{353}} & 244.34 & \secondscore{\underline{131.58}} & \firstscore{\textbf{21.11}} & \textbf{\AllRatio\ct{}} & \Joint{} & \LeftTime{} & \RightTime{} & \textbf{\Pooled\ct{}} & 32.2 & 7.18 \\
\midrule[.55pt]\addlinespace[1.05pt]
LIBERO\,\textdagger{} & 120 & {\underline{107}} & 106 & {\textbf{113}} & 158.11 & {\underline{85.84}} & {\textbf{27.20}} & 3.16\ct{} & 106 & 55.37 & 6.88 & 8.05\ct{} & 14.7 & 6.93 \\
LIBERO-PRO & 72 & {\textbf{65}} & {\underline{63}} & {\textbf{65}} & 254.70 & {\underline{114.15}} & {\textbf{49.67}} & 2.30\ct{} & 60 & 53.63 & 11.14 & 4.81\ct{} & 7.1 & 6.15 \\
LIBERO-90\,\textdagger{} & 32 & {\underline{24}} & {\underline{24}} & {\textbf{32}} & 288.05 & {\underline{173.83}} & {\textbf{2.65}} & 65.57\ct{} & 24 & 52.54 & 2.76 & 19.02\ct{} & 3.6 & 7.21 \\
\addlinespace[1.3pt]
robosuite\,\textdagger{} & 64 & {\underline{50}} & 49 & {\textbf{63}} & 435.49 & {\underline{274.76}} & {\textbf{10.68}} & 25.74\ct{} & 49 & 48.59 & 3.36 & 14.46\ct{} & 48.5 & 6.86 \\
MimicGen & 48 & {\underline{47}} & {\textbf{48}} & {\textbf{48}} & 154.92 & {\underline{69.51}} & {\textbf{6.26}} & 11.10\ct{} & 48 & 69.51 & 6.26 & 11.10\ct{} & 90.3 & 9.83 \\
Meta-World\,\textdagger{} & 32 & {\underline{14}} & {\underline{14}} & {\textbf{32}} & 398.00 & {\underline{195.63}} & {\textbf{2.81}} & 69.67\ct{} & 14 & 38.41 & 2.66 & 14.44\ct{} & 64.7 & 5.36 \\
\midrule[.41pt]
LIBERO + PRO$^\ddagger$ & 128 & \secondscore{\underline{114}} & 113 & \firstscore{\textbf{118}} & 201.07 & \secondscore{\underline{96.02}} & \firstscore{\textbf{38.75}} & \textbf{\ConfirmAll{}} & 110 & 54.66 & 8.90 & \textbf{\ConfirmSpeed{}} & 12.2 & 6.57 \\
\midrule[.52pt]
\multicolumn{15}{@{}l@{}}{\rlap{\makebox[\dimexpr\linewidth-2pt\relax][l]{\textbf{(b) Online reuse}\quad 24 variants $\times$ 6 visits. Empty initial library, first visits included.\hfill Fast$^\star$ to ours\quad\textbf{95.8\% $\rightarrow$ 95.1\%}}}}\\
\smash{\rlap{\color{bluewash}\rule[-3.17pt]{\linewidth}{10.35pt}}}\textbf{All six visits} & 144 & \firstscore{\textbf{138}} & \firstscore{\textbf{138}} & \secondscore{\underline{137}} & 105.63 & \secondscore{\underline{53.68}} & \firstscore{\textbf{19.18}} & \textbf{2.80\ct{}} & 137 & 48.00 & 12.96 & \textbf{3.70\ct{}} & $-$0.05 & 5.42\\
LIBERO & 36 & \textbf{36} & \textbf{36} & \underline{35} & 104.25 & \underline{53.22} & \textbf{16.74} & 3.18\ct{} & 35 & 52.62 & 13.55 & 3.88\ct{} & 1.34 & 6.00\\
LIBERO-PRO & 108 & \textbf{102} & \textbf{102} & \textbf{102} & 106.12 & \underline{53.85} & \textbf{20.02} & 2.69\ct{} & 102 & 46.41 & 12.76 & 3.64\ct{} & $-$0.53 & 5.23\\
\bottomrule\end{tabular*}\endgroup

\end{table*}

\begin{figure*}[!t]
\centering
\includegraphics[width=485.11693pt,height=121.20811pt]{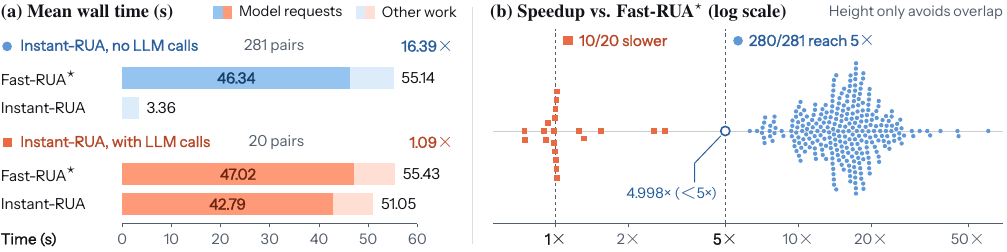}
\caption{\textbf{When does the prepared controller save time?} We group 301 shared successes by whether \ours{} calls the language model. (a) Dark bars show request time. Ratios compare mean wall times. (b) Each mark shows one pair's speedup along the horizontal axis. The ring marks the only no-call pair below 5\ct{}. Task mix differs across groups.}
\label{fig:latency}
\end{figure*}

For the set $J$ of starts solved by both reference $r$ and method $m$, we report the paired speedup
\begin{equation}
 S=\frac{\sum_{i\in J}T_{ri}}{\sum_{i\in J}T_{mi}}.
\end{equation}
Pooling seconds gives long trials their full weight. To include failures, we also divide each method's total seconds by its own number of successes and compare those costs.

\paragraph{Uncertainty.}
We resample task keys within groups, keeping starts and policies together. For confirmation and online trials we group variants by base task. Intervals use percentiles from 10,000 draws. We test success differences by flipping task-level net wins under label exchangeability with Holm correction (Table~\ref{tab:ci}). We report descriptive intervals for online reuse.

\subsection{What Changes with a Prepared Library?}
\label{sec:results}

\paragraph{Success and time.}
On the \Total{} starts in Table~\ref{tab:overall}a, \ours{} solves \Solved{}, Fast-RUA \FastARSolved{} and \faststar{} \FastCachedSolved{}. Against \faststar{} we gain \PointGain{} percentage points (95\% interval \PpCI), with \Up{} wins, \Down{} losses and \Neither{} joint failures. On \Joint{} shared successes, time falls from \LeftTime{} to \RightTime{}\,s (\Pooled\ct{}, 95\% interval \SpeedCI). Four groups achieve both higher success and at least 5\ct{} speedup. Only the pooled success gains survive correction across 14 tests ($p_H=.010$ vs.\ \faststar{}, $.024$ vs.\ Fast-RUA).

\paragraph{Where the time goes.}
Model replies fall from \LeftCalls{} to \RightCalls{} per shared success. Request time drops from \LeftReq{} to \RightReq{}\,s, accounting for \RequestGain\% of the savings. Steps fall \FewerSteps\% (\LeftStep{} to \RightStep{}). Of 281 pairs without a model call, \Faster{} reach 5\ct{}. None of the \Recover{} requiring a reply do (Figure~\ref{fig:latency}).

\paragraph{The cost of a late handoff.}
All 19 switches before motion reproduce \faststar{} actions. After motion, the agent rescues ten of 16 interrupted trials, but all three losses to \faststar{} occur in this group. Our \NewFail{} failures consume \FailureShare\% of elapsed time. Counting them reduces the speedup to \AllRatio\ct{} (\BaseCost{} vs.\ \NewCost{} seconds per success).

\paragraph{Confirmation on LIBERO and PRO.}
Forty standard starts at placement 22 had prior local use. Removing 22 from both suites leaves \StrictSolved{} vs.\ \StrictFastCached{} successes in \StrictN{} starts and \StrictSpeed{} on \StrictJoint{} pairs (Appendix~\ref{app:history}). At placements 23--24, \ours{} solves 118/128 vs.\ 113 for \faststar{}. The difference of 3.91 points has interval $[-0.86,9.68]$. Time falls from 54.66 to 8.90\,s on 110 pairs. Ten failures take 77.8\% of our time. Including them reduces the speedup to \ConfirmAll{} in seconds~per~success.

\begin{table}[t]
\centering
\caption{\textbf{Two reruns on 128 starts.} Direct counts successes without a model call. Cost is total time per success, including failures. Wall, steps and calls are means on joint successes. The star adds \df{} and prefix reuse.}
\label{tab:routes}
\begingroup\tableface\setlength{\tabcolsep}{1.08pt}\renewcommand{\arraystretch}{1.08}
\setlength{\aboverulesep}{1.1pt}\setlength{\belowrulesep}{1.1pt}
\begin{tabular*}{\linewidth}{@{\extracolsep{\fill}}lcccccc@{}}
\toprule
\textbf{Policy} & Solved & Direct & Cost (s) & Wall (s) & Steps & Calls\\
\midrule
\multicolumn{7}{@{}l}{\textit{(a) Which route is available?}\quad 110 shared successes}\\
\midrule
Fast-RUA & \secondscore{\underline{114}} & \na & 203.07 & 110.28 & 175.5 & 7.48\\
\faststar{} & 113 & \na & 96.05 & 54.79 & 174.7 & 7.38\\
No library & \firstscore{\textbf{118}} & 55 & 66.81 & 32.68 & 166.6 & 4.15\\
No skills & \secondscore{\underline{114}} & 92 & \secondscore{\underline{48.10}} & 13.51 & 167.1 & 1.51\\
\textbf{Instant-RUA} & \firstscore{\textbf{118}} & 107 & \firstscore{\textbf{38.76}} & 8.95 & 162.5 & 0.81\\
\midrule
\multicolumn{7}{@{}l}{\textit{(b) Library and ranking}\quad 108 shared successes, 4 of 7 shown}\\
Original, Match & 116 & 106 & \secondscore{\underline{33.76}} & 8.27 & 165.5 & 0.71\\
Original, Utility & \firstscore{\textbf{118}} & 107 & \firstscore{\textbf{32.64}} & 8.23 & 164.1 & 0.71\\
Expanded, Match & \secondscore{\underline{117}} & 106 & 35.79 & 8.28 & 164.0 & 0.71\\
Expanded, Utility & \firstscore{\textbf{118}} & 107 & 38.77 & 8.30 & 162.7 & 0.71\\
\bottomrule\end{tabular*}\endgroup
\end{table}

\begin{table*}[!t]
\centering
\caption{\textbf{Robot-use agents on standard LIBERO.} Seconds per success include failures. Wall time, steps and calls use 43 shared successes. P90 uses nearest rank. Calls count replies or forecasts. The AsyncRUA port simulates overlap with serial requests. Bold and underline mark \rankkey{} in success rate and cost. The star enables \df{} and prefix reuse.}
\label{tab:async}
\begingroup\tableface\fontsize{7.65}{9.5}\selectfont\setlength{\tabcolsep}{1.35pt}\renewcommand{\arraystretch}{1.11}
\setlength{\aboverulesep}{1.36pt}\setlength{\belowrulesep}{1.36pt}
\begin{tabular*}{\linewidth}{@{\extracolsep{\fill}}l cccc cccc ccccc@{}}\toprule
 & \multicolumn{4}{c}{Solved per suite (of 20) $\uparrow$} & \multicolumn{4}{c}{All 80 starts} & \multicolumn{3}{c}{Wall time (s), 43 shared} & \multicolumn{2}{c}{Means on 43} \\
\cmidrule(lr){2-5}\cmidrule(lr){6-9}\cmidrule(lr){10-12}\cmidrule(l){13-14}
\textbf{Agent} & Spatial & Object & Goal & Long & Solved & Rate (\%)$\uparrow$ & Cost (s/solve)$\downarrow$ & Total fail (s) & Mean$\downarrow$ & P50 & P90 & Steps$\downarrow$ & Calls \\
\midrule
SPAR-9B & 20 & 20 & 16 & 18 & 74 & 92.50 & 137.07 & 2,559 & 82.83 & 73.85 & 98.81 & 131.2 & 18.23 \\
AsyncRUA-9B & 20 & 20 & 17 & 20 & 77 & \firstscore{\textbf{96.25}} & 267.93 & 2,526 & 177.95 & 155.84 & 226.83 & 132.0 & 36.84 \\
TurboRUA-4B & 19 & 20 & 12 & 11 & 62 & 77.50 & 421.36 & 13,028 & 208.95 & 114.59 & 435.94 & 140.7 & 10.47 \\
Rehearse-4B & 18 & 20 & 16 & 15 & 69 & 86.25 & \secondscore{\underline{27.84}} & 573 & 17.59 & 13.82 & 28.68 & 143.4 & 12.16 \\
Datum-4B-SFT & 13 & 19 & 16 & 3 & 51 & 63.75 & 114.98 & 3,888 & 39.53 & 34.46 & 47.69 & 141.5 & 10.47 \\
Datum-4B-RL & 18 & 20 & 16 & 12 & 66 & 82.50 & 71.24 & 1,813 & 37.76 & 35.73 & 46.59 & 132.0 & 10.12 \\
\arrayrulecolor{greyRule}\midrule[.32pt]\arrayrulecolor{black}
Fast-RUA-4B-SFT & 14 & 19 & 16 & 9 & 58 & 72.50 & 100.87 & 3,140 & 44.92 & 42.72 & 53.98 & 155.1 & 7.07 \\
Fast-RUA & 18 & 20 & 18 & 15 & 71 & 88.75 & 164.05 & 3,749 & 95.73 & 93.30 & 116.96 & 154.9 & 6.74 \\
Fast-RUA$^\star$ & 18 & 20 & 18 & 15 & 71 & 88.75 & 81.71 & 1,842 & 49.03 & 47.68 & 61.83 & 155.0 & 6.74 \\
\arrayrulecolor{greyRule}\midrule[.32pt]\arrayrulecolor{black}
\smash{\rlap{\color{bluewash}\rule[-3.15pt]{\linewidth}{10.49pt}}}\textbf{Instant-RUA} & 20 & 20 & 20 & 16 & 76 & \secondscore{\underline{95.00}} & \firstscore{\textbf{23.62}} & 1,260 & 6.50 & 2.98 & 6.01 & 143.8 & 0.51 \\
\bottomrule\end{tabular*}\endgroup

\end{table*}

\subsection{How Does Reuse Compare with Other Agents?}

Table~\ref{tab:async} matches 80 LIBERO starts across agents. All see the same initial views and instructions. Appendices~\ref{app:async} and~\ref{app:matched} detail differences in training, inference engines and what counts as a call.

\paragraph{Speed and coverage.}
AsyncRUA \citep{asyncrua} solves 77 starts, one more than \ours{}. On their 73 shared successes, \ours{} uses more steps (169 vs.\ 152) but fewer calls (0.53 vs.\ 42.47). Our port estimates overlap from serial requests. Only two of 3,649 forecasts meet the two-second deadline here. On 62 pairs, TurboRUA \citep{turborua} takes 3.4 fewer steps but spends 211.23\,s per trial compared with our 6.71\,s.

\begin{figure*}[!t]
\centering
\includegraphics[width=483.6943pt,height=215.95526pt]{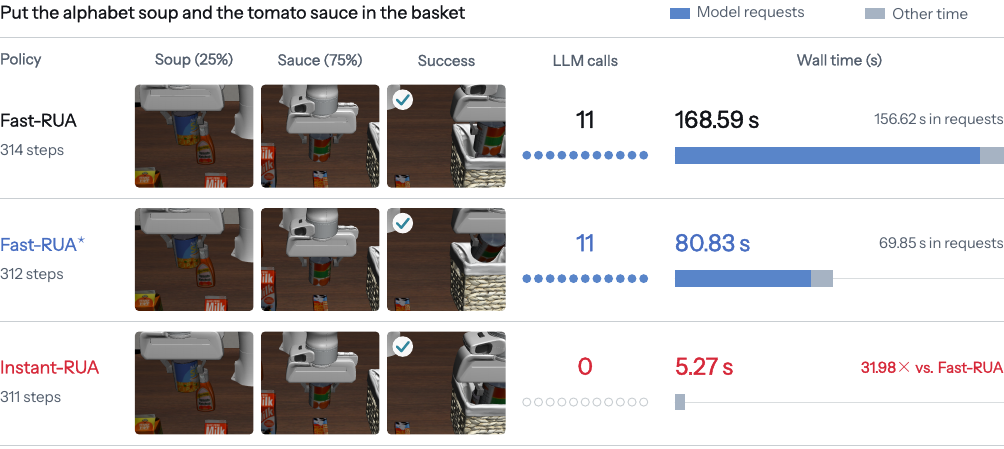}
\caption{\textbf{Less reasoning with nearly identical action counts.} All three methods solve LIBERO-10 task 0 at placement 23. Frames mark 25\%, 75\% and 100\% of the steps. Each filled dot marks one language model call. With no calls, our packing skill achieves a \textbf{31.98\ct{}} speedup over Fast-RUA and \textbf{15.34\ct{}} over \faststar{} on this trial.}
\label{fig:less}
\end{figure*}

\paragraph{Smaller agents.}
On 67 shared successes with Rehearse-4B \citep{rehearse}, we save 11.52\,s and 12.69 replies. Counting failures narrows the ratio from 2.54\ct{} to 1.18\ct{}. Datum-4B \citep{datum} solves 51 starts after supervised training and 66 after reinforcement learning. Its training pool includes these placements. Figures~\ref{fig:less} and~\ref{fig:alternatives} illustrate the difference between direct completion and a costly return to the model.

\paragraph{Limits of an 80-start comparison.}
Fast-WAM and OpenVLA-OFT cost 18.59 and 13.78 seconds per success, below our 23.62. Placement matters. Across 16 public submissions \citep{ruaboard}, success on these two placements differs from the 50-placement rate by at least five points for four submissions. We cannot pair results reported only in aggregate \citep{pear}.

\begin{figure*}[t]
\centering
\includegraphics[width=484.54788pt,height=141.97849pt]{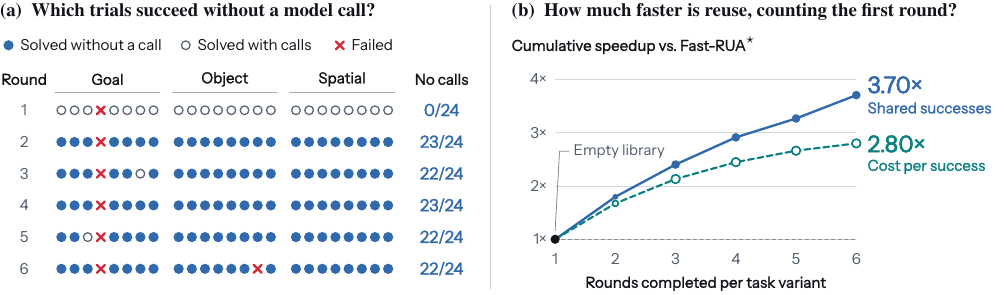}
\caption{\textbf{Starting with no demonstrations.} (a) Each column follows one variant through six placements. With access only to earlier successes in that column, the robot solves 112 of 120 return visits without a model call. (b) Both ratios compare \faststar{} with online reuse and include the first visit. The solid line uses shared successes. The dashed line compares seconds per success, including failures.}
\label{fig:deploy}
\end{figure*}

\subsection{Which Decisions Are Worth Reusing?}

\paragraph{Does the library change which trials succeed?}
The no-library control keeps geometric skills and recovery but never stores experience. Adding a fixed library raises completions without a model call from 55 to 107 (Table~\ref{tab:routes}a). Both variants ultimately solve 118 of 128 starts, with two exclusive wins each. On the 116 they both solve, replies fall from 3.94 to 0.77 and time from 31.22 to 8.71\,s. The library primarily saves the time the agent would have spent solving the same problem. With failures included, the ratio falls from 3.58\ct{} to 1.72\ct{} (Appendix~\ref{app:routing}).

\paragraph{Does the destination need its own correction?}
We disable skills, shortening and language recovery on 192 starts. On the 149 with a candidate program, shifting all contacts by their mean displacement solves 118. Adjusting the grasp alone solves 128. Independent local corrections solve 135. The difference is clearest when the contacts move apart. On 25 cases with $D_{\rm max}\geq20$\,mm, the three methods solve 6, 16 and 18. The cutoff was exploratory on the follow-up and fixed for confirmation (Appendix~\ref{app:geometry}).

A second test fixes the closest visual match. Local correction beats both rigid fits (132 vs.\ 117 and 118). The advantage over moving the grasp alone is smaller (132 vs.\ 127, adjusted $p=.125$). In one bowl transfer, adjusting the release as well as the grasp reduces the final distance to the plate center from 30.4 to 15.2\,mm (Appendix~\ref{app:support}).

\paragraph{How much does the selector add?}
Similarity ranking on the original library already recovers 50 of the 52 additional direct completions (Table~\ref{tab:routes}b). The learned selector and expanded library save 2.57 steps on 115 paired successes. They cost 5.02 more seconds per success when failures count. Omitting a single Long task reverses that difference (Appendix~\ref{app:routing}). These results motivate using a simple visual ranking rule online.

\subsection{When Does Reuse Help Across Tasks?}

\paragraph{Where the success gain comes from.}
The 144 external starts use only skills and recovery. They account for 32 of the 49 net wins over \faststar{}. Shelf and Bread alone account for 29. These skills exploit a green marker and a fixed destination. Omitting both leaves a \WinDropPP{}-point gain and 8.41\ct{} on 299 shared successes. None of the 36 reserved starts has a matching instruction. Both agents solve 30, so this comparison tests skills and recovery alone.

\paragraph{Coverage on LIBERO-90.}
A single teacher attempt per task produces 40 usable programs in 90 tasks. On two new placements of those 40 tasks, reuse with recovery solves 79/80 vs.\ 77 for \faststar{} and runs 9.41\ct{} faster on 76 shared successes. The uncovered tasks are also the most expensive. At placement 26, the reference spends 86\% of its time on them. Even instant success on all covered tasks would cap the cost ratio at 1.21\ct{} if the others stayed unchanged (Appendix~\ref{app:coverage}).

\paragraph{Does success persist?}
We open the gripper and lift for 1.5\,s after the first positive predicate. Requiring success throughout the last half second leaves 201/224 LIBERO-family trials solved by \ours{}, 187 by \faststar{} and 188 by Fast-RUA (Appendix~\ref{app:post}).

\paragraph{Beyond the six suites.}
On three RoboCasa365 tasks we solve 13/18 vs.\ 3 for \faststar{} on PPU and 31/72 vs.\ 7 on L20C. In RoboDojo on Isaac Sim, all three agents stack blocks in six layouts. On bowls, Fast-RUA, \faststar{} and \ours{} solve one, zero and two of three trials, respectively (Appendices~\ref{app:dojo}~and~\ref{app:kitchen}).

\subsection{When Does Online Reuse Pay Off?}
\label{sec:online}

Preparing the library takes \TrainC{} worker-hours (Appendix~\ref{app:clock}). To test reuse without this cost, we start each of 24 variants from 13 familiar tasks with an empty library. Each agent sees the same six new placements in one random order. Only \ours{} retains earlier successes. We excluded Long tasks in advance to limit runtime.

The online agent keeps contact alignment and recovery. We disable task skills, the learned selector and path shortening. Within each panel of Table~\ref{tab:overall}, all methods face the same initial states. Across panels, both task mix and controller design change. Each speedup therefore uses its own paired reference. The difference between the two ratios cannot isolate the effect of the library alone.

\paragraph{The first two visits.}
On every first visit, the online agent issues the same motor commands as \faststar{}. Both solve 23 of 24 trials in about 47.5\,s per shared success. On the second visit, all 23 programs transfer without a model call. By then, cumulative speedup over \faststar{} reaches 1.80\ct{} on shared successes and 1.67\ct{} in seconds per success including failures (Figure~\ref{fig:deploy}).

\begin{table}[!t]
\centering
\caption{\textbf{Online reuse from the first visit.} Solved and cost per success include all attempts. Time, steps and calls are means on starts all three controllers solve. \faststar{} and Online share the same decoder and prefix cache policy.}
\label{tab:visits}
\begingroup\tableface\fontsize{7.8}{9.05}\selectfont
\setlength{\tabcolsep}{1.02pt}\renewcommand{\arraystretch}{1.085}
\setlength{\aboverulesep}{1.25pt}\setlength{\belowrulesep}{1.25pt}
\begin{tabular*}{\linewidth}{@{\extracolsep{\fill}}lccccc@{}}
\toprule
\textbf{Controller} & Solved & Cost (s) & Time (s) & Steps & Calls\\
\midrule
\multicolumn{6}{@{}l}{\textit{First visit}\quad 24 starts, 23 shared successes}\\
Fast-RUA & 23 & 107.68 & 92.41 & 138.61 & 6.43\\
\faststar{} & 23 & 53.64 & 47.45 & 138.78 & 6.61\\
Online & 23 & 53.63 & 47.55 & 138.78 & 6.61\\
\midrule
\multicolumn{6}{@{}l}{\textit{Visits 2--6}\quad 120 starts, 114 shared successes}\\
Fast-RUA & 115 & 105.22 & 93.70 & 140.79 & 6.59\\
\faststar{} & 115 & 53.69 & 48.10 & 140.82 & 6.61\\
Online & 114 & 12.23 & 5.98 & 140.89 & 0.09\\
\midrule
\multicolumn{6}{@{}l}{\textit{All visits}\quad 144 starts, 137 shared successes}\\
Fast-RUA & \textbf{138} & 105.63 & 93.48 & 140.42 & 6.56\\
\faststar{} & \textbf{138} & 53.68 & 48.00 & 140.48 & 6.61\\
\smash{\rlap{\color{bluewash}\rule[-3.1pt]{\linewidth}{9.82pt}}}\textbf{Online} & 137 & \textbf{19.18} & \textbf{12.96} & 140.53 & \textbf{1.18}\\
\bottomrule
\end{tabular*}\endgroup

\end{table}

\paragraph{Which experience gets reused?}
The robot finds a match on 115 of 120 return visits. It selects the first success 59 times and a later one 56 times. By visit six, only 3 of 23 matches use the first success. Isolating the benefit of updates requires a control that stores only the first success.

\paragraph{Where does the time go?}
On the 114 shared return successes, elapsed time falls from 48.10 to 5.98\,s (8.04\ct{}). Including first visits gives 137 shared successes (\mbox{Table~\ref{tab:visits}}). Relative to \faststar{}, calls fall from 6.61 to 1.18 while steps change from 140.48 to 140.53. Waiting for model replies drops from 39.69 to 7.10\,s, accounting for 93\% of the time saved. Overall, the online controller runs \textbf{3.70\ct{}} faster than \faststar{} (95\% interval $[3.53,3.88]$) and 7.21\ct{} faster than autoregressive Fast-RUA.

\paragraph{When is there nothing to reuse?}
All three agents fail on every placement of one bowl-to-stove variant. Its library stays empty. This single column in Figure~\ref{fig:deploy} accounts for all five unmatched return visits and 28.2\% of online time.

\paragraph{Can the agent recover?}
Of 115 matches, 112 succeed without a model call and two after a handoff. In the remaining trial, a blocked descent stops the gripper above the cream cheese. Both references adjust the wrist and descend again. Our controller closes early and hands off after 73 of 280 steps.

Online reuse solves 137/144 starts (95.1\%) vs.\ 138/144 (95.8\%) for both references. The difference is $-0.69$ percentage points (95\% interval $[-1.92,0]$). One discordant outcome cannot establish equal reliability. Including failures, cost falls from 53.68 to 19.18 seconds per success (\textbf{2.80\ct{}} vs.\ \faststar{}, Appendix~\ref{app:online}).

\section{Conclusion}
\label{sec:conclusion}

A familiar task in a new scene need not require a new plan. This observation motivates a shift \emph{from faster reasoning to less reasoning}. By separating reusable decisions from scene-dependent geometry, \ours{} enables robots to retain successful programs, adapt individual contacts to new observations, and invoke the language model selectively when execution requires further reasoning.

Our results demonstrate that the benefits of reasoning can extend beyond the episode in which it occurs. With a prepared library and geometric skills, robots can benefit from prior experience on their first visit. Alternatively, an online controller can accumulate experience through its own successful executions. In both settings, the opportunity for acceleration arises from preserving decisions that remain valid across episodes. As tasks recur, the cost of solving them once can be shared across subsequent executions.

An important challenge, however, lies in determining when continued reuse becomes more costly than renewed reasoning. A convincing visual match may still lead to an unsuccessful motion, leaving the robot in a more difficult state with fewer opportunities for recovery. Future work could address this challenge by jointly estimating the benefits of immediate execution and the potential cost of delayed intervention. Ultimately, reducing the need for reasoning requires understanding when reasoning is most valuable.
\clearpage
\pdfbookmark[0]{References}{references}
\begingroup
\let\originalbibitem\bibitem
\def\balancekey{asyncrua}
\renewcommand{\bibitem}[2][]{%
  \def\itemkey{#2}%
  \ifx\itemkey\balancekey\ifnum\value{page}=10\newpage\fi\fi
  \originalbibitem[#1]{#2}%
  \rightskip=0pt plus .7em\parfillskip=0pt plus .16\linewidth\relax}
\bibliography{refs}
\bibliographystyle{icml2027}
\endgroup
\clearpage
\appendix
\onecolumn
\supplementtrue
\pdfbookmark[0]{Supplementary material}{supplement}
\clearpage
\begingroup
\newcommand{\suppFast}{Fast-RUA$^{\star}$}
\newcommand{\snav}[2]{\hyperref[#1]{#2}\enspace\pageref{#1}}
\newenvironment{evidencetable}[2]{%
  \par\noindent\begin{minipage}{\linewidth}\centering
  \captionof{table}{#2}\label{#1}%
}{\par\end{minipage}\par}
\newenvironment{evidencefigure}{%
  \par\noindent\begin{minipage}{\linewidth}\centering
}{\par\end{minipage}\par}
\newcommand{\smtable}{\tableface\renewcommand{\arraystretch}{1.18}\setlength{\tabcolsep}{2pt}}
\raggedbottom
\setlength{\parskip}{5pt}
\captionsetup{skip=5pt,singlelinecheck=false,justification=raggedright}
\section{Experimental Populations and Reproducibility}
\label{app:data}

The full controller and both references share 368 starts. Appendix~\ref{app:online} studies 144 separate starts. Within each block we match task, prompt, instruction, device, budget, state and both camera views. LIBERO uses ten settling steps before observation. We count every subsequent step, including camera adjustments. Replays check outcomes without adding trials. We report repetitions and interventions separately.

\begin{evidencetable}{tab:studyguide}{\textbf{Populations and controls.} The 192 primary LIBERO and PRO starts include 64 at placement 22 and 128 at confirmation. The 192 in the coordinate test retain those 128 and replace the first 64 with the follow-up. Switches describe Instant-RUA variants. Shortening applies only when the library is active.}
\begingroup\smtable\fontsize{8}{10.6}\selectfont
\begin{tabular*}{\linewidth}{@{\extracolsep{\fill}}lclcccl@{}}
\toprule
Study & Starts & Source of layouts & Skills & Shorten & Recover & Analysis and page \\
\midrule
Primary & 368 & 192 Std./PRO, 32 LIBERO-90, 144 external & Yes & Yes & Yes & \snav{tab:fast_cached}{By benchmark}\\
Online & 144 & 24 variants with six visits each & No & No & Yes & \snav{app:online}{Empty library}\\
Route ablation & 128 & Standard and PRO at 23 and 24 & Varies & Yes & Yes & \snav{app:routing}{Skill and library}\\
Other agents & 80 & Standard, positions 23 and 24 & Yes & Yes & Yes & \snav{app:matched}{Matched policies}\\
Follow-up & 64 & Standard (40) at 1, PRO (24) at 30 & Yes & Varies & Yes & \snav{app:recovery64}{Nine policies}\\
New placements & 64 & Standard (40) by hash, PRO (24) at 31 & Yes & Yes & Yes & \snav{app:replays}{Recovery policies}\\
Coordinate test & 192 & Confirmation and follow-up & No & No & No & \snav{app:support}{149 library offers}\\
\bottomrule
\end{tabular*}
\endgroup
\end{evidencetable}

\begin{evidencefigure}
\includegraphics[width=485.40373pt,height=80.52132pt]{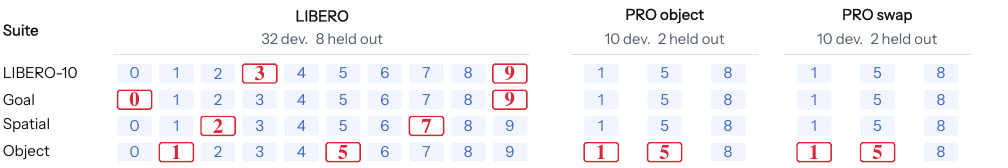}
\captionof{figure}{\textbf{Task identities in standard LIBERO and LIBERO-PRO.} Red outlines identify the eight base tasks and four variants withheld from fitting and validation. Blue cells indicate the 52 development keys. Indices start at zero.}
\label{fig:split}
\end{evidencefigure}

\paragraph{Separation within the study.}
We collect standard LIBERO demonstrations for development tasks at placements 2--5 and run a teacher at 17. We fit on 6, 9, 10, 11 and 18, validate on 7, 8 and 19, and allow 0 and 1 for PRO calibration. A preliminary version runs at 21. We run the primary controller at 22 and freeze it for confirmation at 23--24. Each method has 220, 280, 300 and 520 steps in Spatial, Object, Goal and LIBERO-10, respectively. For LIBERO-90 see Appendix~\ref{app:coverage}. The PRO object variant of LIBERO-10 task 5 has a conflicting instruction and goal. We retain all starts for this variant and report a separate~sensitivity~check.

\paragraph{How much overlap can we rule out?}
The six-suite workload spans \TaskCount{} task keys and \UniqueWords{} normalized instructions. All 368 states and all 368 pairs of initial RGB views have distinct digests. The development audit found no exact match among 1,031 task--placement records, \AuditedStates{} serialized states, \AuditedPairs{} RGB pairs and 882 encoded pairs. The image checks cover RGB only. Similar scenes and upstream exposure remain possible. The released model's training configuration allows the full range of indices~0--49.

\paragraph{Previous evaluations.}
\label{app:history}
The first 9,840 local records include all 40 standard starts at 22. An expanded 10,964-record index also covers earlier work at 40--49, often by task and placement only. Across 364 local directories and archives we screened 41,197 score files, including later repetitions. File and episode times place the 40 matches before our runs, with identical states and both raw and encoded views. We find no earlier key for the 128 confirmation or 64 follow-up starts. Logs can be incomplete and file dates can change. These earlier scores supplied no fitting labels or programs but may have influenced our~engineering~decisions.

\paragraph{Reproducibility checks.}
We verify initial states and cameras within a block, then check each saved control stream, action count and verdict against its replay. Three Meta-World blocks straddled a server restart. We preserved the device, order and completed episodes and charged both warm-ups in the sensitivity check. A new process replayed the remaining saved controls after an early PRO replay exit. The archive includes manifests, digests, per-trial results and scripts. Only offline collection for the 74 additional LIBERO-90 tasks allowed a change of device for three pending teacher episodes.

\clearpage
\section{Program Construction and Selection}
\label{app:controller}
\begingroup\setlength{\parskip}{3.4pt}

Fast-RUA \texttt{5fcb7f31} runs with thinking mode disabled (8,192 reply tokens, 65,536 context). \suppFast{} and \ours{} cache prefixes per episode and verify up to seven draft tokens from \texttt{z-lab/Qwen3.8-27B-DFlash2} (\texttt{0bdb9774}) against greedy predictions. Prefix tokens, positions, image tensors and grids must match exactly.

\paragraph{Construction.}
Compile 2--40 calls, repeating the last target if still holding. Merge anchors within 22\,mm. For a push, take the first target within 10\,mm of the minimum height. Top-down retries may relax blockage and jam filters. Retaining the shortest fitting success per start expands 149 image and 166 metric programs to 361 and 382.

\paragraph{Matching.}
Match instructions exactly after lowercasing and trimming spaces and periods. Correlate image ($R$) and top-down ($F$) patches. Grid $F$ starts at $(-12,-512)$\,mm with 2\,mm cells. Encode height $z$ in metres as $\mathrm{clip}(\mathrm{round}(860z+8),1,255)$ with blurred $Y/4,C_r,C_b$. Penalize shifts by 0.00062 per cell. Let $D,e$ denote coarse and patch mean absolute errors, $p$ peak correlation and $g$ its gap after suppression. $F$ requires at least one pick and matches for all picks. Let $m$ count missing non-picks.

\begin{evidencetable}{tab:registration}{\textbf{Registration thresholds.} Pairs list picks first, then non-picks. Only picks need a gap. Radii are in cells. Search is per axis.}
\begingroup\smtable\fontsize{8}{10.6}\selectfont
\begin{tabular*}{\linewidth}{@{\extracolsep{\fill}}lccccccccc@{}}
\toprule
Frame & Width & Coarse width & Max \textit{D} & Search & Patch & Min \textit{p} & Max \textit{e} & Suppress & Min \textit{g}\\
\midrule
Image & 256 & 24 & 14 & 23 & 11 / 19 & 0.72 / 0.57 & 23 & 6 & 0.014\\
Top-down & 512 & 32 & 18 & 43 & 27 / 42 & 0.50 / 0.40 & 26 & 8 & 0.008\\
\bottomrule
\end{tabular*}\endgroup
\end{evidencetable}

Let $d$ be native pixel shift, $k$ the recorded step count and $s,a$ the minimum and mean local quality. Keep $r_R>0.435$ or $r_F>0.335$ and round $r,s$ to five decimals.
\begin{align*}
q_R &= p-e/128-0.03d/24, & r_R &= 0.48s+0.52a-0.013D-0.00031k,\\
q_F &= p-e/125-0.4\max(0,0.045-g), & r_F &= 0.42s+0.58a-0.019D-0.00031k-0.071m.
\end{align*}

\paragraph{Transfer and selection.}
$R$ requires all anchors, shifts under 45 native pixels per axis and reprojection error at most five pixels. Back-project at the taught height and reject any invalid shift or offset over 65\,mm. In Eqs.~\ref{eq:assign}--\ref{eq:shift}, $\lambda=2$\,mm per call, $\rho_R=90$\,mm and $\rho_F=77$\,mm. Keep two matches per frame at most and shorten only the best in each. We set $\tau=0.15$ manually. In Eq.~\ref{eq:reward}, $\alpha=0.19$, $\beta=0.035$ and $T_c=7$\,s imply minimum success utility 0.775.

\paragraph{Features and ties.}
The 29 features are the metric flag, zero-based rank, shortcut flag, per-frame match count $\min(n,4)/4$, $r,s,\min(s,0.85),s-r$, maximum and mean planar shifts times ten, anchor count over four, closes over two, calls over ten, registered 3D length, maximum height times three, minimum height times ten, maximum planar reach, an indicator for reach above 0.75\,m and eleven substring tests (\emph{basket, bowl, plate, book, stove, moka, mug, drawer, both, on the, push}). Distances use metres. The 128 trees have maximum depth 11, minimum leaf size two, feature fraction 0.76 and seed 210213. Library expansion preserves the scorer. Ties favor image over metric, then first match, shortcut, second match.

\subsection{Constructing a Shorter Candidate}
\label{app:retime}
For \emph{place}, \emph{put} or \emph{push}, inspect each close (opening below 0.05) following target $g$. Up to the next gripper command or move with a gripper value, require only moves, at least three targets, a lift within 39\,mm of $g$ horizontally and a destination $d$ at least 68\,mm away. Keep other sequences unchanged. For an approach within 45\,mm of $g$, set the height to $\max(g_z+55,z-32)$, with all heights in~millimetres.

Lift above $g$, traverse and descend to $d$. For original maximum carry height $h$, set clearance $c=\max(g_z,d_z)+66$ or $\max(g_z+171,d_z+46)$ for a basket. Traverse at $\max(h-23,c)$ for three targets and $\max(h,c)+26$ for longer paths. If the next command opens to at least 0.95 and withdrawal rises over 40\,mm within a 34\,mm horizontal radius, merge release into withdrawal. In a bowl-to-stove transfer, grasp and release shifts have lengths 101 and 8\,mm and differ by 96\,mm. Shortening lowers the approach from 132.8 to 100.8\,mm at fixed carry height (144\,mm). Only the shortcut flag changes, raising predicted utility from 0.8572 to 0.8589. At full length Mean fails at step 160, while Grasp and Local succeed at 121 and 120. Destination errors are 47.9, 7.9 and 0\,mm, respectively.

\paragraph{Repairs.}
Past 715\,mm planar reach, try the taught pitch then $80,72,64,57,49$ degrees. For blockage above 9\,mm error, allow a taught correction, early contact before closing or support in transit. Contact and support require planar errors under 24 and 22\,mm and vertical errors in $(-12,46)$ and $(-12,50)$\,mm, respectively. Missed grasps interrupt execution.
\endgroup

\clearpage
\section{Task Priors and External Simulators}
\label{app:externalcontrol}
\begingroup\setlength{\parskip}{2.5pt}

Skills use text and robot state. We map depth to robot coordinates with camera calibration and exclude the arm with a robot mask. The controller receives no target masks or object poses. See \texttt{implementation/}.

\begin{evidencetable}{tab:skillrules}{\textbf{When a skill takes precedence.} LIBERO and PRO follow the order below. LIBERO-90 checks book placement and bowl stacking first. The last three rows cover all external tasks. Units are millimetres and 8-bit channels.}
\begingroup\smtable\renewcommand{\arraystretch}{1.10}
\begin{tabular*}{\linewidth}{@{\extracolsep{\fill}}l>{\raggedright\arraybackslash}p{.227\linewidth}p{.586\linewidth}@{}}
\toprule
Skill & Instruction or setting & Detection and control \\
\midrule
Basket & Two distinct groceries, tomato sauce alone or cream cheese alone &
Pack by increasing grasp height (boxes 23, cans 66, ketchup 136) with mount correction. On lids at 94--99, green channel standard deviation below 15 indicates soup, otherwise sauce.\\
Mug & White, red or yellow-and-white mugs to plates &
Fit lips of radius 30--62. Test $G-B>24$ for yellow then $R-G>24$ for red with over 4.7\% support. Default to white. Test opposing grasps.\\
Drawer & Open a layer, optionally inserting a bowl or cheese in the top drawer &
Find three handles 45--90 apart vertically. Pull lower handles from the front. Sweep the top one and remeasure its extension.\\
Bowl & Bowl onto a plate, optionally with spatial relations &
Fit neutral rims of radius 48--97. Require $R-B>35$, $R>100$, $B>20$ on the plate band. Test yaw $0,\pm30,\pm60,\pm86$ degrees, both sides and 100\% or 70\% opening. Reject finger risk above ten. Try the lowest-cost reachable plan (see \texttt{burst/rim.py}).\\
\midrule
Panda cubes & Lift or stack up to three cubes &
Fit square tops of side 23--67, aspect ratio above 0.85 and dominant channel above 48 and $1.25$ times each other channel. Pinch at 55\% of edge height, trying two orthogonal headings.\\
Panda goods & Can or bread to a marked cell &
Check rim clearance and use zero yaw for Can or the fitted box axis for Bread. Allow one refit.\\
Sawyer & Green cube to blue bin or blue cube to shelf &
Fit spans of 25--60 with dominant channel above 128 and $1.5$ times each other channel. For Bin, reserve 52 and 35 inside the red rim and use 60\% opening.\\
\bottomrule
\end{tabular*}\endgroup
\end{evidencetable}

\begin{evidencetable}{tab:external}{\textbf{Every external task.} Arrows compare \suppFast{} to Instant-RUA for seeds 941--956. Means use the $|J|$ mutual successes. The groups are robosuite, MimicGen and Meta-World. These 144 starts bypass the library and selector.}
\begingroup%
\tableface%
\rmfamily\color{black}\setlength{\tabcolsep}{2.1pt}\renewcommand{\arraystretch}{1.06}%
\setlength{\aboverulesep}{.73pt}\setlength{\belowrulesep}{.80pt}%
\setlength{\cmidrulekern}{1.9pt}\setlength{\cmidrulewidth}{.32pt}%
\renewcommand{\pair}[2]{\textnormal{\textcolor{black}{#1}}\kern.15em\textnormal{\textcolor{black}{$\rightarrow$}}\kern.15em{#2}}%
\begin{tabular*}{\linewidth}{@{\extracolsep{\fill}\hskip\tabcolsep}lccccccc}
\arrayrulecolor{black}\toprule[.60pt]\arrayrulecolor{greyRule}
\textcolor{ink}{\textbf{Subset}} & \textcolor{ink}{\textbf{$N$}} & \textcolor{ink}{\textbf{Solved\,$\uparrow$}} & \textcolor{ink}{\textbf{$|J|$}} & \textcolor{ink}{\textbf{Seconds\,$\downarrow$}} & \textcolor{ink}{\textbf{Steps\,$\downarrow$}} & \textcolor{ink}{\textbf{Replies\,$\downarrow$}} & \textcolor{ink}{\textbf{Ratio\,$\uparrow$}} \\
\arrayrulecolor{black}\midrule[.38pt]\arrayrulecolor{greyRule}
Lift & 16 & \pair{16}{16} & 16 & \pair{20.52}{2.86} & \pair{55.2}{40.4} & \pair{3.00}{0.00} & 7.18\ct{} \\
Stack & 16 & \pair{15}{16} & 15 & \pair{33.22}{3.31} & \pair{126.1}{75.5} & \pair{5.13}{0.00} & 10.03\ct{} \\
Can & 16 & \pair{16}{16} & 16 & \pair{89.43}{3.93} & \pair{219.4}{139.9} & \pair{12.25}{0.00} & 22.77\ct{} \\
Bread & 16 & \pair{2}{15} & 2 & \pair{61.78}{3.18} & \pair{164.0}{109.0} & \pair{7.50}{0.00} & 19.42\ct{} \\
\midrule[.35pt]
Stack D1 & 16 & \pair{16}{16} & 16 & \pair{34.87}{4.62} & \pair{138.2}{96.9} & \pair{5.50}{0.19} & 7.55\ct{} \\
Three D0 & 16 & \pair{16}{16} & 16 & \pair{101.10}{7.09} & \pair{332.0}{185.4} & \pair{13.88}{0.38} & 14.26\ct{} \\
Three D1 & 16 & \pair{16}{16} & 16 & \pair{72.56}{7.08} & \pair{310.9}{227.8} & \pair{10.94}{0.25} & 10.25\ct{} \\
\midrule[.35pt]
Shelf & 16 & \pair{0}{16} & 0 & \textcolor{slate}{\na{}} & \textcolor{slate}{\na{}} & \textcolor{slate}{\na{}} & \textcolor{slate}{\na{}} \\
Bin & 16 & \pair{14}{16} & 14 & \pair{38.41}{2.66} & \pair{313.4}{248.6} & \pair{5.36}{0.00} & 14.44\ct{} \\
\arrayrulecolor{black}\bottomrule[.6pt]
\end{tabular*}%
\arrayrulecolor{black}\endgroup%

\end{evidencetable}

\paragraph{Perception inputs.}
On 156 development starts without language recovery, the controller solves 151 with the robot mask, 143 when we hide it online and 148 when we also rebuild the maps without it. All retain simulator depth. We have not tested predicted metric depth and masks together. With actions and outcomes fixed on the 110 shared confirmation successes, a 5\ct{} speedup over \suppFast{} allows \ours{} an extra $54.66/5-8.90\approx2.03$\,s per episode on average.

\paragraph{Observations and exposure.}
Robosuite 1.5.2 and MimicGen (\texttt{c0fbff22}) allow 1,000 steps at 20\,Hz. For Bread, one of four cells has the highest projected surface score on every trial. For Shelf, we back-project the marker. Meta-World 3.1.2 allows 500 steps at 80\,Hz. We used seeds 731--736 for development and 911--926 for earlier tests.

\begin{evidencetable}{tab:cues}{\textbf{Same skills, different first decision.} We add two optional Python methods to \suppFast{}. First is the mean initial language request in seconds. Fail sums failure time. Other means include all attempts. All 128 episodes replay.}
\begingroup\smtable\renewcommand{\arraystretch}{1.09}\setlength{\tabcolsep}{1.3pt}
\begin{tabular*}{\linewidth}{@{\extracolsep{\fill}}lcccccccccccc@{}}
\toprule
 &\multicolumn{6}{c}{Bread, 16 starts} &\multicolumn{6}{c}{Shelf, 16 starts}\\
\cmidrule(lr){2-7}\cmidrule(l){8-13}
Method & Solve & First & Fail (s) & Wall (s) & Steps & Calls & Solve & First & Fail (s) & Wall (s) & Steps & Calls\\
\midrule
Fast-RUA & 3 & 8.36 & 15,786 & 1,010.1 & 610.3 & 40.81 & 0 & 9.35 & 3,985 & 249.0 & 495.8 & 15.31 \\
\suppFast{} & 2 & 6.31 & 10,631 & 671.9 & 598.3 & 38.25 & 0 & 6.98 & 1,993 & 124.6 & 500.0 & 16.75 \\
\suppFast{} + API & 7 & 7.12 & 7,938 & 546.0 & 410.4 & 27.19 & 0 & 7.46 & 1,794 & 112.2 & 500.0 & 14.62 \\
Instant-RUA & 15 & \na & 461 & 32.1 & 179.3 & 2.56 & 16 & \na & 0 & 2.7 & 293.4 & 0.00 \\
\bottomrule\end{tabular*}\endgroup

\end{evidencetable}

\paragraph{Goal cues and skill access.}
Telling \suppFast{} about the gray cell or green marker changes Bread successes from two to one (disjoint) and leaves Shelf at zero. Neither sandbox-tested tool is called in 669 cells over 32 starts (83 added tokens). Direct dispatch solves 31. Bread 955 fails after 168 skill and 832 recovery steps (461\,s).
\endgroup

\clearpage
\section{Paired Execution and Failure Costs}
\label{app:paired}
\begingroup
\setlength{\parskip}{4pt}
\captionsetup{skip=3pt}
\begin{evidencetable}{tab:fast_cached}{\textbf{\suppFast{} to Instant-RUA.} Means and speedup use the $J$ trials both solve. Decoding changes seven verdicts.}
\begingroup%
\tableface%
\rmfamily\color{black}\setlength{\tabcolsep}{2.1pt}\renewcommand{\arraystretch}{1.02}%
\setlength{\aboverulesep}{.73pt}\setlength{\belowrulesep}{.80pt}%
\setlength{\cmidrulekern}{1.9pt}\setlength{\cmidrulewidth}{.32pt}%
\renewcommand{\pair}[2]{\textnormal{\textcolor{black}{#1}}\kern.15em\textnormal{\textcolor{black}{$\rightarrow$}}\kern.15em{#2}}%
\begin{tabular*}{\linewidth}{@{\extracolsep{\fill}\hskip\tabcolsep}lccccccc}
\arrayrulecolor{black}\toprule[.60pt]\arrayrulecolor{greyRule}
\multicolumn{3}{c}{\textcolor{black}{\textbf{All starts}}} & \multicolumn{5}{c}{\textcolor{black}{\textbf{Mutual successes}}} \\
\cmidrule(lr){1-3}\cmidrule(lr){4-8}
\textcolor{ink}{\textbf{Group}} & \textcolor{ink}{\textbf{$N$}} & \textcolor{ink}{\textbf{Solved\,$\uparrow$}} & \textcolor{ink}{\textbf{$|J|$}} & \textcolor{ink}{\textbf{Seconds\,$\downarrow$}} & \textcolor{ink}{\textbf{Steps\,$\downarrow$}} & \textcolor{ink}{\textbf{Replies\,$\downarrow$}} & \textcolor{ink}{\textbf{Speedup\,$\uparrow$}} \\
\arrayrulecolor{black}\midrule[.38pt]\arrayrulecolor{greyRule}
LIBERO & 120 & \textbf{\pair{106}{113}} & 106 & \pair{55.37}{6.88} & \pair{175.5}{160.7} & \pair{7.43}{0.50} & \textbf{8.05\ct{}} \\
LIBERO-PRO & 72 & \textbf{\pair{63}{65}} & 60 & \pair{53.63}{11.14} & \pair{169.6}{162.6} & \pair{7.28}{1.13} & \textcolor{accent}{\textbf{4.81\ct{}}} \\
LIBERO-90 & 32 & \textbf{\pair{24}{32}} & 24 & \pair{52.54}{2.76} & \pair{146.2}{142.6} & \pair{7.21}{0.00} & \textbf{19.02\ct{}} \\
robosuite & 64 & \textbf{\pair{49}{63}} & 49 & \pair{48.59}{3.36} & \pair{134.9}{86.4} & \pair{6.86}{0.00} & \textbf{14.46\ct{}} \\
MimicGen & 48 & \pair{48}{48} & 48 & \pair{69.51}{6.26} & \pair{260.4}{170.0} & \pair{10.10}{0.27} & \textbf{11.10\ct{}} \\
Meta-World & 32 & \textbf{\pair{14}{32}} & 14 & \pair{38.41}{2.66} & \pair{313.4}{248.6} & \pair{5.36}{0.00} & \textbf{14.44\ct{}} \\
\midrule[.35pt]
\textbf{\textbf{Pooled}} & \textbf{368} & \textcolor{black}{\textbf{\pair{304}{353}}} & \textbf{301} & \textbf{\pair{55.16}{6.53}} & \textbf{\pair{185.3}{153.1}} & \textbf{\pair{7.62}{0.45}} & \textcolor{black}{\textbf{8.44\ct{}}} \\
\arrayrulecolor{black}\bottomrule[.6pt]
\end{tabular*}%
\arrayrulecolor{black}\endgroup%

\end{evidencetable}
\begin{evidencetable}{tab:fast_autoregressive}{\textbf{Fast-RUA to Instant-RUA.} The paired set changes with the reference. All three methods succeed on 299 starts.}
\begingroup%
\tableface%
\rmfamily\color{black}\setlength{\tabcolsep}{2.1pt}\renewcommand{\arraystretch}{1.02}%
\setlength{\aboverulesep}{.73pt}\setlength{\belowrulesep}{.80pt}%
\setlength{\cmidrulekern}{1.9pt}\setlength{\cmidrulewidth}{.32pt}%
\renewcommand{\pair}[2]{\textnormal{\textcolor{black}{#1}}\kern.15em\textnormal{\textcolor{black}{$\rightarrow$}}\kern.15em{#2}}%
\begin{tabular*}{\linewidth}{@{\extracolsep{\fill}\hskip\tabcolsep}lccccccc}
\arrayrulecolor{black}\toprule[.60pt]\arrayrulecolor{greyRule}
\multicolumn{3}{c}{\textcolor{black}{\textbf{All starts}}} & \multicolumn{5}{c}{\textcolor{black}{\textbf{Mutual successes}}} \\
\cmidrule(lr){1-3}\cmidrule(lr){4-8}
\textcolor{ink}{\textbf{Group}} & \textcolor{ink}{\textbf{$N$}} & \textcolor{ink}{\textbf{Solved\,$\uparrow$}} & \textcolor{ink}{\textbf{$|J|$}} & \textcolor{ink}{\textbf{Seconds\,$\downarrow$}} & \textcolor{ink}{\textbf{Steps\,$\downarrow$}} & \textcolor{ink}{\textbf{Replies\,$\downarrow$}} & \textcolor{ink}{\textbf{Speedup\,$\uparrow$}} \\
\arrayrulecolor{black}\midrule[.38pt]\arrayrulecolor{greyRule}
LIBERO & 120 & \textbf{\pair{107}{113}} & 107 & \pair{111.04}{6.87} & \pair{178.2}{162.2} & \pair{7.58}{0.50} & \textbf{16.17\ct{}} \\
LIBERO-PRO & 72 & \pair{65}{65} & 62 & \pair{107.46}{10.92} & \pair{172.5}{164.6} & \pair{7.37}{1.10} & \textbf{9.84\ct{}} \\
LIBERO-90 & 32 & \textbf{\pair{24}{32}} & 24 & \pair{103.42}{2.76} & \pair{147.5}{142.6} & \pair{7.25}{0.00} & \textbf{37.43\ct{}} \\
robosuite & 64 & \textbf{\pair{50}{63}} & 50 & \pair{96.64}{3.37} & \pair{136.5}{87.0} & \pair{6.72}{0.00} & \textbf{28.66\ct{}} \\
MimicGen & 48 & \textbf{\pair{47}{48}} & 47 & \pair{138.65}{6.27} & \pair{242.5}{169.6} & \pair{9.26}{0.28} & \textbf{22.12\ct{}} \\
Meta-World & 32 & \textbf{\pair{14}{32}} & 14 & \pair{78.76}{2.66} & \pair{313.6}{248.6} & \pair{5.43}{0.00} & \textbf{29.62\ct{}} \\
\midrule[.35pt]
\textbf{\textbf{Pooled}} & \textbf{368} & \textcolor{black}{\textbf{\pair{307}{353}}} & \textbf{304} & \textbf{\pair{110.12}{6.51}} & \textbf{\pair{183.9}{153.9}} & \textbf{\pair{7.53}{0.44}} & \textcolor{black}{\textbf{16.92\ct{}}} \\
\arrayrulecolor{black}\bottomrule[.6pt]
\end{tabular*}%
\arrayrulecolor{black}\endgroup%

\end{evidencetable}
\begin{evidencetable}{tab:fail}{\textbf{Failures and deadlines.} We show failure counts and means. Time per start and per success includes all attempts. Dashes denote undefined means. On PRO, charging failures reduces the gain over \suppFast{} from 4.81\ct{} to 2.30\ct{}.}
\begingroup\tableface
\setlength{\tabcolsep}{2pt}\renewcommand{\arraystretch}{1.02}
\setlength{\aboverulesep}{.88pt}\setlength{\belowrulesep}{.88pt}
\setlength{\cmidrulekern}{1.9pt}\setlength{\cmidrulewidth}{.32pt}
\begin{tabular*}{\linewidth}{@{\extracolsep{\fill}}ll@{\hspace{1.8em}}cccc@{\hspace{1.8em}}ccc@{\hspace{1.8em}}cc@{}}
\toprule
 & & \multicolumn{4}{c}{Failed attempts} & \multicolumn{3}{c}{Solved by deadline} & \multicolumn{2}{c@{}}{Elapsed seconds}\\
\cmidrule(lr){3-6}\cmidrule(lr){7-9}\cmidrule(l){10-11}
\textbf{Group} & Policy & $n$ & Seconds & Steps & Calls & 10\,s & 60\,s & 300\,s & Per start & Per success\\
\midrule\arrayrulecolor{greyRule}
LIBERO & Fast-RUA & 13 & 387.4 & 399.8 & 20.2 & 0 & 4 & 106 & 141.0 & 158.1 \\
 & Fast-RUA$^{\star}$ & 14 & 230.7 & 406.1 & 22.1 & 0 & 81 & 106 & 75.8 & 85.8 \\
 & \textbf{\ours{}} & 7 & 330.0 & 472.1 & 28.0 & 106 & 109 & 113 & 25.6 & 27.2 \\
\midrule[.35pt]
LIBERO-PRO & Fast-RUA & 7 & 1371.9 & 314.3 & 50.6 & 0 & 6 & 65 & 229.9 & 254.7 \\
 & Fast-RUA$^{\star}$ & 9 & 425.7 & 278.7 & 39.1 & 0 & 48 & 63 & 99.9 & 114.2 \\
 & \textbf{\ours{}} & 7 & 362.2 & 293.1 & 30.7 & 56 & 63 & 65 & 44.8 & 49.7 \\
\midrule[.35pt]
LIBERO-90 & Fast-RUA & 8 & 553.9 & 600.0 & 30.6 & 0 & 0 & 24 & 216.0 & 288.0 \\
 & Fast-RUA$^{\star}$ & 8 & 363.8 & 600.0 & 34.4 & 0 & 19 & 24 & 130.4 & 173.8 \\
 & \textbf{\ours{}} & 0 & \textcolor{slate}{\na{}} & \textcolor{slate}{\na{}} & \textcolor{slate}{\na{}} & 32 & 32 & 32 & 2.7 & 2.7 \\
\midrule[.35pt]
robosuite & Fast-RUA & 14 & 1210.2 & 733.9 & 48.6 & 0 & 16 & 50 & 340.2 & 435.5 \\
 & Fast-RUA$^{\star}$ & 15 & 738.8 & 683.0 & 43.3 & 0 & 32 & 49 & 210.4 & 274.8 \\
 & \textbf{\ours{}} & 1 & 457.2 & 1000.0 & 41.0 & 63 & 63 & 63 & 10.5 & 10.7 \\
\midrule[.35pt]
MimicGen & Fast-RUA & 1 & 764.3 & 1000.0 & 37.0 & 0 & 0 & 47 & 151.7 & 154.9 \\
 & Fast-RUA$^{\star}$ & 0 & \textcolor{slate}{\na{}} & \textcolor{slate}{\na{}} & \textcolor{slate}{\na{}} & 0 & 16 & 48 & 69.5 & 69.5 \\
 & \textbf{\ours{}} & 0 & \textcolor{slate}{\na{}} & \textcolor{slate}{\na{}} & \textcolor{slate}{\na{}} & 44 & 48 & 48 & 6.3 & 6.3 \\
\midrule[.35pt]
Meta-World & Fast-RUA & 18 & 248.3 & 496.2 & 15.1 & 0 & 0 & 14 & 174.1 & 398.0 \\
 & Fast-RUA$^{\star}$ & 18 & 122.3 & 500.0 & 16.3 & 0 & 14 & 14 & 85.6 & 195.6 \\
 & \textbf{\ours{}} & 0 & \textcolor{slate}{\na{}} & \textcolor{slate}{\na{}} & \textcolor{slate}{\na{}} & 32 & 32 & 32 & 2.8 & 2.8 \\
\arrayrulecolor{black}\bottomrule\end{tabular*}\endgroup

\end{evidencetable}
\smallskip\begin{evidencefigure}
\resizebox{.95\linewidth}{!}{\includegraphics[width=470.31604pt,height=104.20364pt]{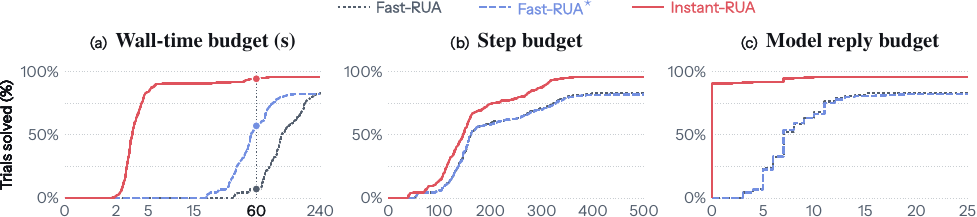}\unskip}
\captionof{figure}{\textbf{Completions by budget.} Each curve counts successes among 368 fixed trajectories. Panel (a) uses $\log(1+t)$ spacing. By 60\,s Fast-RUA, \suppFast{} and \ours{} solve 26, 210 and 347 trials.}
\label{fig:deadline}
\end{evidencefigure}

\small\textbf{Can timeouts close the gap?} A fivefold cost gain on confirmation permits 2,266\,s for 118 successes and ten failures. Failures alone take 3,556\,s. Cap both agents' recorded times at $d$, retaining all observed successes. Between consecutive times the cost ratio is a ratio of affine functions of $d$, hence monotone or constant. Checking all endpoints gives at most 3.94\ct{} at $d=117.96$\,s, even with hindsight. This bound applies only to a common timeout on fixed traces.
\par\endgroup

\clearpage
\section{Uncertainty Across Tasks and Variants}
\label{app:family}

\begin{evidencefigure}
\includegraphics[width=486.54208pt,height=112.67305pt]{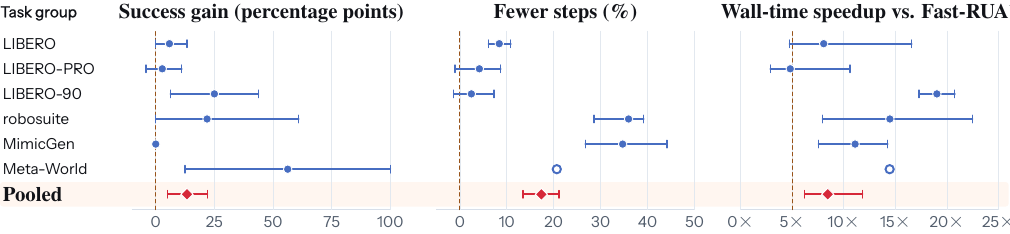}
\captionof{figure}{\textbf{Variation across tasks relative to \suppFast{}.} Diamonds mark pooled estimates. 95\% intervals use 10,000 task bootstrap draws. Dashed guides denote zero gain in success or steps and a fivefold speedup. Open circles omit intervals based on one task.}
\label{fig:intervals}
\end{evidencefigure}

\begin{evidencetable}{tab:ci}{\textbf{Each task key sampled as a unit.} $K_J$ of $K$ tasks have a shared success. W/L gives exclusive wins for Instant-RUA and its reference. \emph{Draws} counts valid time ratios. We flip task signs under label exchangeability with Holm correction for all 14 success tests.}
\begingroup%
\footnotesize%
\rmfamily\color{black}\setlength{\tabcolsep}{2.1pt}\renewcommand{\arraystretch}{1.06}%
\setlength{\aboverulesep}{.73pt}\setlength{\belowrulesep}{.80pt}%
\setlength{\cmidrulekern}{1.9pt}\setlength{\cmidrulewidth}{.32pt}%
\renewcommand{\pair}[2]{\textnormal{\textcolor{black}{#1}}\kern.15em\textnormal{\textcolor{black}{$\rightarrow$}}\kern.15em{#2}}%
\begin{tabular*}{\linewidth}{@{\extracolsep{\fill}\hskip\tabcolsep}llcccccccc}
\arrayrulecolor{black}\toprule[.60pt]\arrayrulecolor{greyRule}
\multicolumn{2}{c}{\textcolor{black}{\textbf{}}} & \multicolumn{2}{c}{\textcolor{black}{\textbf{Tasks}}} & \multicolumn{3}{c}{\textcolor{black}{\textbf{Paired success}}} & \multicolumn{2}{c}{\textcolor{black}{\textbf{Timing}}} & \multicolumn{1}{c}{\textcolor{black}{\textbf{}}} \\
\cmidrule(lr){3-4}\cmidrule(lr){5-7}\cmidrule(lr){8-9}
\textcolor{ink}{\textbf{Group}} & \textcolor{ink}{\textbf{Ref.}} & \textcolor{ink}{\textbf{$K$}} & \textcolor{ink}{\textbf{$K_J$}} & \textcolor{ink}{\textbf{W/L}} & \textcolor{ink}{\textbf{$\Delta$ pp}} & \textcolor{ink}{\textbf{95\% CI}} & \textcolor{ink}{\textbf{Time ratio CI}} & \textcolor{ink}{\textbf{Draws}} & \textcolor{ink}{\textbf{$p_{\rm adj}$}} \\
\arrayrulecolor{black}\midrule[.38pt]\arrayrulecolor{greyRule}
LIBERO & Fast-RUA$^{\star}$ & 40 & 36 & 7/0 & 5.8 & [0.0, 13.3] & [4.74, 16.57] & 10000 & $=1.000$ \\
 & Fast-RUA & 40 & 36 & 6/0 & 5.0 & [0.0, 11.7] & [9.50, 32.96] & 10000 & $=1.000$ \\
\midrule[.35pt]
LIBERO-PRO & Fast-RUA$^{\star}$ & 24 & 22 & 5/3 & 2.8 & [-4.2, 11.1] & [2.88, 10.61] & 10000 & $=1.000$ \\
 & Fast-RUA & 24 & 22 & 3/3 & 0.0 & [-6.9, 8.3] & [5.95, 21.22] & 10000 & $=1.000$ \\
\midrule[.35pt]
LIBERO-90 & Fast-RUA$^{\star}$ & 16 & 12 & 8/0 & 25.0 & [6.2, 43.8] & [17.28, 20.76] & 10000 & $=1.000$ \\
 & Fast-RUA & 16 & 12 & 8/0 & 25.0 & [6.2, 43.8] & [34.41, 40.75] & 10000 & $=1.000$ \\
\midrule[.35pt]
robosuite & Fast-RUA$^{\star}$ & 4 & 4 & 14/0 & 21.9 & [0.0, 60.9] & [7.94, 22.46] & 10000 & $=1.000$ \\
 & Fast-RUA & 4 & 4 & 13/0 & 20.3 & [0.0, 56.2] & [15.29, 43.46] & 10000 & $=1.000$ \\
\midrule[.35pt]
MimicGen & Fast-RUA$^{\star}$ & 3 & 3 & 0/0 & 0.0 & [0.0, 0.0] & [7.55, 14.26] & 10000 & $=1.000$ \\
 & Fast-RUA & 3 & 3 & 1/0 & 2.1 & [0.0, 6.2] & [15.52, 25.49] & 10000 & $=1.000$ \\
\midrule[.35pt]
Meta-World & Fast-RUA$^{\star}$ & 2 & 1 & 18/0 & 56.2 & [12.5, 100.0] & \textcolor{slate}{\na{}} & 7417 & $=1.000$ \\
 & Fast-RUA & 2 & 1 & 18/0 & 56.2 & [12.5, 100.0] & \textcolor{slate}{\na{}} & 7417 & $=1.000$ \\
\midrule[.35pt]
\textbf{Pooled} & \textbf{Fast-RUA$^{\star}$} & \textbf{89} & \textbf{78} & \textbf{52/3} & \textbf{13.3} & \textbf{[5.2, 22.0]} & \textbf{[6.21, 11.80]} & \textbf{10000} & \textbf{$=0.010$} \\
 & Fast-RUA & 89 & 78 & 49/3 & 12.5 & [4.9, 20.9] & [12.50, 23.52] & 10000 & $=0.024$ \\
\arrayrulecolor{black}\bottomrule[.6pt]
\end{tabular*}%
\arrayrulecolor{black}\endgroup%

\end{evidencetable}

\begin{evidencetable}{tab:family}{\textbf{Each base task sampled with its variants.} Time uses $J$ pairs and cost all $N$ trials. We report 95\% intervals and Holm-adjusted $p_H$ for eight additional base-task sign tests.}
\begingroup\tableface\setlength{\tabcolsep}{2pt}\renewcommand{\arraystretch}{1.12}
\begin{tabular*}{\linewidth}{@{\extracolsep{\fill}}llccccccccc@{}}\toprule
Population & Ref. & $N$ & $K$ & $J$ & $K_J$ & $W/L$ & Success gain (pp) & Time ratio & Cost ratio & $p_H$\\\midrule
Primary & Fast-RUA$^{\star}$ & 368 & 65 & 301 & 56 & 52/3 & $13.32\ [5.34,22.38]$ & $8.44\ [5.56,13.20]$ & $6.23\ [3.69,11.58]$ & 0.006\\
 & Fast-RUA & 368 & 65 & 304 & 56 & 49/3 & $12.50\ [4.85,21.24]$ & $16.92\ [11.24,26.36]$ & $11.58\ [7.37,20.14]$ & 0.010\\
\addlinespace[2pt]
Std. + PRO & Fast-RUA$^{\star}$ & 192 & 40 & 166 & 36 & 12/3 & $4.69\ [0.00,9.90]$ & $6.50\ [3.88,12.86]$ & $2.72\ [1.94,4.88]$ & 0.656\\
 & Fast-RUA & 192 & 40 & 169 & 36 & 9/3 & $3.12\ [-0.98,8.33]$ & $13.13\ [7.90,25.53]$ & $5.50\ [3.73,9.53]$ & 1.000\\
\addlinespace[2pt]
Confirmation & Fast-RUA$^{\star}$ & 128 & 40 & 110 & 36 & 8/3 & $3.91\ [-0.86,9.68]$ & $6.14\ [3.70,12.45]$ & $2.48\ [1.87,4.18]$ & 1.000\\
 & Fast-RUA & 128 & 40 & 111 & 36 & 7/3 & $3.12\ [-1.61,8.93]$ & $12.23\ [7.37,24.73]$ & $5.19\ [4.03,8.28]$ & 1.000\\
\addlinespace[2pt]
Reserved & Fast-RUA$^{\star}$ & 36 & 8 & 30 & 6 & 0/0 & $0.00\ [0.00,0.00]$ & $2.27\ [1.18,18.07]$ & $1.30\ [1.07,1.64]$ & 1.000\\
 & Fast-RUA & 36 & 8 & 30 & 6 & 0/0 & $0.00\ [0.00,0.00]$ & $4.49\ [2.36,35.44]$ & $2.27\ [1.55,3.34]$ & 1.000\\
\bottomrule\end{tabular*}\endgroup

\end{evidencetable}

\paragraph{Resampling units.}
Draw ten tasks per standard suite with all starts and policies. Tasks 1, 5 and 8 bring both PRO variants. The full panel adds four strata of sizes 16, 4, 3 and 2. The reserved subset draws from its eight base tasks. All 10,000 family draws give defined ratios. Identical reserved outcomes give a zero-width interval that cannot establish equivalence.

\paragraph{Two contradictory instructions.}
On two PRO starts the language goal differs from the scored goal. Both policies fail. Keeping them, failures consume 43.3\% of \suppFast{} time and 77.8\% of Instant-RUA time. Excluding them changes confirmation cost from 96.02 vs.\ 38.75 to 86.06 vs.\ 29.21 seconds per success (2.95\ct{}). For PRO alone, the cost ratio rises from 1.82\ct{} to 2.37\ct{}.

\clearpage
\section{Library Coverage and Sensitivity to the Benchmark Mix}
\label{app:coverage}
\begingroup\setlength{\parskip}{3pt}

\begin{evidencetable}{tab:crossing}{\textbf{Identity and library access.} Match means at least one entry for the normalized instruction. Arrows compare \suppFast{} with Instant-RUA on $J$ pairs.}
\begingroup\tableface\setlength{\tabcolsep}{2pt}\renewcommand{\arraystretch}{1.1}
\begin{tabular*}{\linewidth}{@{\extracolsep{\fill}}lllccccccccc@{}}\toprule
& & & & \multicolumn{3}{c}{Initial decision} & \multicolumn{2}{c}{Outcome} & \multicolumn{3}{c}{Mutual successes} \\
\cmidrule(lr){5-7}\cmidrule(lr){8-9}\cmidrule(lr){10-12}
\textbf{Group} & Identity & Match & $N$ & Skill & Reuse & Defer & Solved & $J$ & Wall (s) & Steps & Calls \\ \midrule
Std. + PRO & Reserved & No & 36 & 21 & 0 & 15 & \pair{30}{30} & 30 & \pair{52.26}{23.02} & \pair{145.9}{142.3} & \pair{7.30}{2.87} \\
Std. + PRO & Development & No & 6 & 6 & 0 & 0 & \pair{0}{5} & 0 & \na & \na & \na \\
90 & Extension & No & 6 & 6 & 0 & 0 & \pair{0}{6} & 0 & \na & \na & \na \\
\midrule
Std. + PRO & Development & Yes & 150 & 64 & 82 & 4 & \pair{139}{143} & 136 & \pair{55.29}{5.20} & \pair{179.4}{165.6} & \pair{7.40}{0.26} \\
90 & Extension & Yes & 26 & 10 & 16 & 0 & \pair{24}{26} & 24 & \pair{52.54}{2.76} & \pair{146.2}{142.6} & \pair{7.21}{0.00} \\
\bottomrule\end{tabular*}\endgroup

\end{evidencetable}

On reserved identities both solve 18/24 standard (2.58\ct{}) and 12/12 PRO (1.91\ct{}).

\begin{evidencetable}{tab:mix}{\textbf{Task omissions.} Each row independently compares \suppFast{} to Instant-RUA. Shelf and Bread lead in net wins.}
\begingroup%
\tableface%
\rmfamily\color{black}\setlength{\tabcolsep}{2.1pt}\renewcommand{\arraystretch}{1.06}%
\setlength{\aboverulesep}{.73pt}\setlength{\belowrulesep}{.80pt}%
\setlength{\cmidrulekern}{1.9pt}\setlength{\cmidrulewidth}{.32pt}%
\renewcommand{\pair}[2]{\textnormal{\textcolor{black}{#1}}\kern.15em\textnormal{\textcolor{black}{$\rightarrow$}}\kern.15em{#2}}%
\begin{tabular*}{\linewidth}{@{\extracolsep{\fill}\hskip\tabcolsep}lccccccc}
\arrayrulecolor{black}\toprule[.60pt]\arrayrulecolor{greyRule}
\textcolor{ink}{\textbf{Sensitivity}} & \textcolor{ink}{\textbf{$N$}} & \textcolor{ink}{\textbf{Solved\,$\uparrow$}} & \textcolor{ink}{\textbf{$|J|$}} & \textcolor{ink}{\textbf{Seconds\,$\downarrow$}} & \textcolor{ink}{\textbf{Steps\,$\downarrow$}} & \textcolor{ink}{\textbf{Replies\,$\downarrow$}} & \textcolor{ink}{\textbf{Ratio\,$\uparrow$}} \\
\arrayrulecolor{black}\midrule[.38pt]\arrayrulecolor{greyRule}
\textbf{Primary} & 368 & \pair{304}{353} & 301 & \pair{55.16}{6.53} & \pair{185.3}{153.1} & \pair{7.62}{0.45} & 8.44\ct{} \\
Drop the 40 repeats & 328 & \pair{269}{316} & 266 & \pair{55.24}{6.57} & \pair{186.9}{152.5} & \pair{7.67}{0.45} & 8.40\ct{} \\
LIBERO groups only & 224 & \pair{193}{210} & 190 & \pair{54.47}{7.70} & \pair{169.9}{159.0} & \pair{7.36}{0.64} & 7.07\ct{} \\
Drop two by net wins & 336 & \pair{302}{322} & 299 & \pair{55.12}{6.55} & \pair{185.5}{153.4} & \pair{7.62}{0.45} & 8.41\ct{} \\
Drop two by seconds & 336 & \pair{272}{321} & 269 & \pair{50.39}{6.65} & \pair{174.6}{152.0} & \pair{6.97}{0.48} & 7.57\ct{} \\
Drop one per group & 312 & \pair{250}{297} & 247 & \pair{49.58}{6.95} & \pair{162.4}{142.3} & \pair{6.84}{0.52} & 7.13\ct{} \\
\arrayrulecolor{black}\bottomrule[.6pt]
\end{tabular*}%
\arrayrulecolor{black}\endgroup%

\end{evidencetable}

Dropping one task at a time gives \SingleDrop{}. Excluding the conflicting instruction leaves 63 vs.\ 65 PRO successes on 69 starts with the same 60 timing pairs.

\begin{evidencetable}{tab:ext}{\textbf{Additional coverage checks.} LIBERO-90, then skills without templates on reserved tasks.}
\begingroup%
\tableface%
\rmfamily\color{black}\setlength{\tabcolsep}{2.1pt}\renewcommand{\arraystretch}{1.06}%
\setlength{\aboverulesep}{.73pt}\setlength{\belowrulesep}{.80pt}%
\setlength{\cmidrulekern}{1.9pt}\setlength{\cmidrulewidth}{.32pt}%
\renewcommand{\pair}[2]{\textnormal{\textcolor{black}{#1}}\kern.15em\textnormal{\textcolor{black}{$\rightarrow$}}\kern.15em{#2}}%
\begin{tabular*}{\linewidth}{@{\extracolsep{\fill}\hskip\tabcolsep}lccccccc}
\arrayrulecolor{black}\toprule[.60pt]\arrayrulecolor{greyRule}
\textcolor{ink}{\textbf{Subset}} & \textcolor{ink}{\textbf{$N$}} & \textcolor{ink}{\textbf{Solved\,$\uparrow$}} & \textcolor{ink}{\textbf{$|J|$}} & \textcolor{ink}{\textbf{Seconds\,$\downarrow$}} & \textcolor{ink}{\textbf{Steps\,$\downarrow$}} & \textcolor{ink}{\textbf{Replies\,$\downarrow$}} & \textcolor{ink}{\textbf{Ratio\,$\uparrow$}} \\
\arrayrulecolor{black}\midrule[.38pt]\arrayrulecolor{greyRule}
Original 16 & 16 & \pair{12}{16} & 12 & \pair{54.70}{2.77} & \pair{148.4}{141.2} & \pair{7.33}{0.00} & 19.73\ct{} \\
Added 74 & 74 & \pair{37}{71} & 37 & \pair{75.22}{4.77} & \pair{183.6}{134.2} & \pair{9.22}{0.24} & 15.78\ct{} \\
\textbf{All 90} & 90 & \textcolor{black}{\textbf{\pair{49}{87}}} & 49 & \pair{70.20}{4.28} & \pair{175.0}{135.9} & \pair{8.76}{0.18} & \textcolor{black}{\textbf{16.41\ct{}}} \\
\midrule[.35pt]
Transfer, LIBERO held & 8 & \pair{6}{7} & 6 & \pair{50.37}{2.82} & \pair{143.7}{134.2} & \pair{7.33}{0.00} & 17.87\ct{} \\
Transfer, PRO held & 4 & \pair{4}{4} & 4 & \pair{49.77}{15.05} & \textcolor{accent}{\pair{149.5}{162.5}} & \pair{7.00}{1.75} & \textcolor{accent}{\textbf{3.31\ct{}}} \\
\arrayrulecolor{black}\bottomrule[.6pt]
\end{tabular*}%
\arrayrulecolor{black}\endgroup%

\end{evidencetable}

\paragraph{Changing the controller.}
For the first 16 tasks selected by wording we teach at 3 and 17, develop at 18--19 and test at 21--22 (600 steps). Task 17 retains a filename mismatch. At 26, door and object skills and teachers at 17 cover 74 more tasks. With no templates we solve 62/64 at 27 and 44/48 PRO at 27--28 vs.\ 42 for \suppFast{}.

\begin{evidencetable}{tab:conditional}{\textbf{One compiled example per covered task.} At 32--33, the last three receive the example. No skills. Fail sums failure time. W/L counts Local wins and losses. Arrows point to Local. All 400 episodes replay.}
\begingroup\smtable\renewcommand{\arraystretch}{1.07}
\begin{tabular*}{\linewidth}{@{\extracolsep{\fill}}lcccccccccc@{}}
\toprule
&\multicolumn{5}{c}{All 80 attempts}& \multicolumn{5}{c}{Shared successes, reference $\to$ Local}\\
\cmidrule(lr){2-6}\cmidrule(l){7-11}
Method & Direct & Final & Total fail (s) & s/success & W/L & $J$ & Wall (s) & Steps & Calls & Speedup\\
\midrule
Fast-RUA & \na & 75 & 2,974 & 149.86 & 4/0 & 75 & \pair{110.20}{6.02} & \pair{154.2}{150.9} & \pair{7.61}{0.37} & 18.31\ct{} \\
\suppFast{} & \na & 77 & 1,362 & 79.02 & 3/1 & 76 & \pair{59.85}{6.36} & \pair{156.7}{151.6} & \pair{7.79}{0.43} & 9.41\ct{} \\
\midrule
Mean & 60 & 75 & 1,838 & 38.83 & 5/1 & 74 & \pair{14.01}{6.46} & \pair{173.4}{152.6} & \pair{1.41}{0.45} & 2.17\ct{} \\
Match + short & 74 & 77 & 497 & 12.07 & 3/1 & 76 & \pair{5.64}{6.28} & \pair{142.8}{147.7} & \pair{0.32}{0.43} & 0.90\ct{} \\
\textbf{Local} & 75 & 79 & 412 & 11.44 & \multicolumn{6}{c}{Five policies solve 68 starts in common. Local averages 6.28\,s on these.} \\
\bottomrule\end{tabular*}\endgroup

\end{evidencetable}

\paragraph{Selection and cost.}
No task supplied fitting labels. Eight have similar instructions. Local vs.\ Mean is 16/1 directly. Final gain vs.\ \suppFast{} is 2.5 points $[-2.5,7.5]$. Including 41,046 teacher seconds gives 0.15\ct{} at two requests per covered task. Parity takes 16.

\paragraph{A coverage bound.}
At 26, \suppFast{} solves 38/40 covered and 11/50 other tasks. Keep the latter at 17,092 of 19,878\,s. Even 40 free successes cap the cost ratio at $(19{,}878/49)/(17{,}092/51)=1.21$. Parity needs at least 12 passes of 90 requests including acquisition. Three covered recoveries are unmeasured. No CPU time enters this bound.
\endgroup

\clearpage
\section{Controller Interfaces and Comparisons with Prior Work}
\label{app:async}
All ports share two 512-pixel views before preprocessing, a 20\,Hz Panda and the limits in Appendix~\ref{app:data}.

\begin{evidencetable}{tab:ports}{\textbf{How we count one policy call.} The star denotes \df{} verification and prefix caching.}
\begingroup\smtable\renewcommand{\arraystretch}{1.10}
\begin{tabular*}{\linewidth}{@{\extracolsep{\fill}}llll@{}}
\toprule
Policy & Learned component & Output counted as one call & Execution before next request\\
\midrule
OpenVLA-OFT & 7B, unified LIBERO & Eight parallel actions & Up to eight controls\\
Fast-WAM & Two-view LIBERO & 32 actions, ten denoising steps & Up to ten controls\\
SPAR-9B & 9B, synchronous & Updated command & Complete preceding motion\\
AsyncRUA-9B & Same 9B & Update or forecast & Overlap subject to pause threshold\\
TurboRUA-4B & 4B, reinforcement learning & Sampled command request & Synchronous motion\\
Rehearse-4B & 4B, supervised & Greedy action reply & Synchronous motion\\
Datum-4B & 4B, SFT or RL & One sampled decision & Current observation only\\
Fast-RUA-4B-SFT & 4B, supervised & One code reply & Execute generated cell\\
Fast-RUA & 27B, SFT and RL & One code reply & Execute generated cell\\
\faststar{} & Same 27B & One verified reply & Execute generated cell\\
Instant-RUA & Same 27B and selector & One reply if needed & Skill or program before recovery\\
\bottomrule\end{tabular*}\endgroup
\end{evidencetable}

\begingroup\small\setlength{\parskip}{3pt}
\textbf{Chunks.} OpenVLA-OFT uses the 300k L1 head with suite normalization. Fast-WAM skips video prediction. We charge preprocessing and unused actions. Both use BF16 and $224^2$ inputs. Fast-WAM normally allows 400 or 700 actions after 30 settling steps.

\textbf{Small agents.} TurboRUA samples at temperature 1, top-$p$ 0.95 with mixed FP32/BF16 weights. Two corrected stop checks preserve both failures and 46 reply lengths. Rehearse uses greedy BF16 decoding with exact prefix caching. None of 2,690 decision views matches an RGB digest in its 110,514-image training index. Similar views may occur.

\textbf{Datum.} Both checkpoints sample at temperature 1, top-$p$ 1 with per-start seeds and repair. One decision allows 2,048 tokens plus up to 1,024 for actions after capped reasoning. All 80 starts meet the published 2\,cm SFT exclusion criterion. RL can draw all 80. Actual draws are unknown. Four trials reach 60 decisions. Lifting that cap reproduces all four action prefixes and still fails at 520 steps after 99 (Rehearse), 69 (SFT), 63 and 84 (RL) decisions.

\textbf{Forecasting.} We mirror views, swap left/right and allow 60 updates. SPAR runs in reverse order at 24. The greedy BF16 port keeps up to 24 draft tokens and lacks vLLM suffix decoding, cross-turn caching and CUDA graphs. Requests run serially with simulated overlap. Only 71 provisional steps execute. On 73 pairs, AsyncRUA raises logical time from 96.05 to 207.11\,s and wall time from 102.21 to 226.29\,s. Faster serving could change its decisions.

\textbf{Serving checks.} All 240 same-device reruns preserve controls and verdicts. On 58 successes shared with Fast-RUA-4B-SFT, the three policies Fast-RUA, \suppFast{} and \ours{} take 101.39, 51.41 and 6.73\,s, respectively. They use 168.9, 169.3 and 155.4 steps and 7.02, 7.03 and 0.53 calls. Table~\ref{tab:async} uses the 4B-SFT runs. TurboRUA lists 46 starts as RL candidates. TurboRUA, Fast-RUA and \ours{} solve all 34 others, none from Long.

\textbf{Serving load.} Across 240 repeats, using 15 devices instead of five changes speedup from 7.75 to 7.64\ct{}. On mutual successes, \ours{} saves 4.24\,s $[-0.65,8.11]$ vs.\ OpenVLA-OFT and 10.36\,s $[5.61,14.13]$ vs.\ Fast-WAM.

\par\endgroup

\subsection{What the Original Studies Time}
\label{app:published}

\begin{evidencetable}{tab:published}{\textbf{Published comparisons.} Compare only within rows. Success uses $N$ trials, shared time uses $J$ joint successes. FlashRUA reports mean calls on each method's own successes. Dashes mark missing values.}
\begingroup\smtable\renewcommand{\arraystretch}{1.10}
\begin{tabular*}{\linewidth}{@{\extracolsep{\fill}}llccccc@{}}
\toprule
Change & Benchmark & $N$ & $J$ & Success (\%) & All trials (s) & Joint successes (s)\\
\midrule
\pair{SPAR sync.}{AsyncRUA} & LIBERO & 2,000 & 1,977 & \pair{99.45}{99.30} & \pair{11.47}{7.92} & \pair{11.30}{7.75}\\
 & LIBERO-Plus & 10,030 & 8,819 & \pair{90.15}{90.50} & \pair{12.91}{9.51} & \pair{11.44}{7.87}\\
 & LIBERO-PRO & 8,000 & 5,930 & \pair{77.85}{79.40} & \pair{14.86}{11.59} & \pair{11.30}{7.78}\\
\pair{ORA}{SpecRUA} & LIBERO-PRO & 240 & 188 & \pair{82.1}{87.9} & \pair{776.9}{628.4} & \na\\
 & RoboTwin 2.0 & 150 & 105 & \pair{73.3}{80.7} & \pair{1190.3}{959.9} & \na\\
\midrule
Change & Benchmark & $N$ & & Success (\%) & \multicolumn{2}{c@{}}{Calls on own successes}\\
\midrule
\pair{Fast-RUA SFT}{SFT + RL} & RoboLab-120 & 240 & & \pair{42.1}{50.8} & \multicolumn{2}{c@{}}{\na}\\
\pair{Fast-RUA}{FlashRUA} & LIBERO & 40 & & \pair{50.0}{55.0} & \multicolumn{2}{c@{}}{\pair{20.6}{4.1}}\\
 & LIBERO-PRO & 80 & & \pair{37.5}{53.8} & \multicolumn{2}{c@{}}{\na}\\
\pair{AtomHarness w/o takeover}{full} & LIBERO-PRO & 800 & & \pair{86.1}{92.0} & \multicolumn{2}{c@{}}{\na}\\
 & RoboTwin 2.0 & 500 & & \pair{62.0}{62.6} & \multicolumn{2}{c@{}}{\na}\\
\bottomrule
\end{tabular*}\endgroup
\end{evidencetable}

AsyncRUA times waiting plus motion at 20\,Hz with up to 100 updates \citep{asyncrua}. SpecRUA uses a remote planner \citep{specrua}. FlashRUA reports calls on 20 vs.\ 22 successes \citep{flashrua}. Both AtomHarness variants allow 9,000 PRO steps \citep{atomharness}.

\clearpage
\section{Matched Comparisons on Standard LIBERO}
\label{app:matched}
We match placement, text, state and both raw and encoded views at 23 and 24, then replay controls. Times exclude warm-up. No videos are used. Fast-WAM (78/80) and OpenVLA-OFT (73/80) cost 18.59 and 13.78 seconds per success vs.\ 23.62 for \ours{}.
\begin{evidencetable}{tab:match}{\textbf{Matched outcomes.} Means use $J$ shared successes. In (a), failures give total seconds and mean steps and calls. Red marks failure, gray success. Each suite lists tasks 0--9 at placements 23 (top) and 24 (bottom). In (b), wins favor \ours{}. Intervals resample tasks by suite with placements paired.}
\begingroup\tableface
\newcommand{\taskgroups}{\hbox{\scriptsize
  \makebox[10.5mm]{Spatial}\hspace{1mm}\makebox[10.5mm]{Object}\hspace{1mm}%
  \makebox[10.5mm]{Goal}\hspace{1mm}\makebox[10.5mm]{Long}}}
\newcommand{\resultdot}[2]{{\ifnum#1=1\color{primary}\else\color{muted!75!white}\fi\rule[#2]{.87mm}{1.01mm}}}
\newcommand{\resultpair}[2]{\hbox to 1.05mm{\rlap{\resultdot{#1}{1.01mm}}\resultdot{#2}{-.29mm}\hss}}
\newcommand{\tenset}[2]{\resultfive#1\resultfive#2}
\newcommand{\resultfive}[5]{\resultpair#1\resultpair#2\resultpair#3\resultpair#4\resultpair#5}
\newcommand{\taskmarks}[1]{\raisebox{0pt}[2.15mm][.42mm]{\hbox{\ifcase#1%
\or 
\tenset{{00}{00}{00}{00}{00}}{{00}{10}{00}{00}{00}}\kern1mm%
\tenset{{00}{00}{10}{00}{00}}{{00}{00}{01}{00}{01}}\kern1mm%
\tenset{{00}{00}{00}{10}{00}}{{01}{00}{00}{00}{00}}\kern1mm%
\tenset{{00}{00}{00}{01}{00}}{{00}{00}{00}{00}{00}}%
\or 
\tenset{{00}{00}{00}{00}{00}}{{10}{00}{00}{00}{00}}\kern1mm%
\tenset{{00}{00}{00}{00}{00}}{{00}{00}{00}{00}{00}}\kern1mm%
\tenset{{00}{00}{00}{01}{00}}{{00}{00}{00}{00}{00}}\kern1mm%
\tenset{{00}{00}{00}{00}{00}}{{00}{00}{00}{00}{00}}%
\or 
\tenset{{00}{00}{00}{00}{00}}{{00}{00}{00}{00}{00}}\kern1mm%
\tenset{{00}{00}{00}{00}{00}}{{00}{00}{00}{00}{00}}\kern1mm%
\tenset{{11}{00}{00}{01}{00}}{{00}{00}{10}{00}{00}}\kern1mm%
\tenset{{00}{00}{01}{00}{00}}{{00}{00}{00}{00}{10}}%
\or 
\tenset{{00}{00}{00}{00}{00}}{{00}{00}{00}{00}{00}}\kern1mm%
\tenset{{00}{00}{00}{00}{00}}{{00}{00}{00}{00}{00}}\kern1mm%
\tenset{{11}{00}{00}{00}{00}}{{10}{00}{00}{00}{00}}\kern1mm%
\tenset{{00}{00}{00}{00}{00}}{{00}{00}{00}{00}{00}}%
\or 
\tenset{{00}{00}{00}{00}{00}}{{00}{00}{00}{00}{10}}\kern1mm%
\tenset{{00}{00}{00}{00}{00}}{{00}{00}{00}{00}{00}}\kern1mm%
\tenset{{11}{00}{01}{11}{00}}{{11}{00}{00}{00}{10}}\kern1mm%
\tenset{{00}{00}{10}{11}{00}}{{11}{00}{00}{11}{11}}%
\or 
\tenset{{00}{00}{00}{00}{11}}{{00}{00}{00}{00}{00}}\kern1mm%
\tenset{{00}{00}{00}{00}{00}}{{00}{00}{00}{00}{00}}\kern1mm%
\tenset{{11}{00}{00}{11}{00}}{{00}{00}{00}{00}{00}}\kern1mm%
\tenset{{00}{00}{00}{01}{00}}{{10}{00}{00}{11}{01}}%
\or 
\tenset{{00}{00}{10}{00}{11}}{{10}{01}{00}{00}{11}}\kern1mm%
\tenset{{00}{00}{00}{00}{00}}{{00}{00}{00}{10}{00}}\kern1mm%
\tenset{{00}{00}{00}{11}{00}}{{11}{00}{00}{00}{00}}\kern1mm%
\tenset{{00}{01}{11}{11}{11}}{{11}{11}{11}{11}{11}}%
\or 
\tenset{{00}{00}{00}{00}{11}}{{00}{00}{00}{00}{00}}\kern1mm%
\tenset{{00}{00}{00}{00}{00}}{{00}{00}{00}{00}{00}}\kern1mm%
\tenset{{00}{00}{00}{11}{00}}{{11}{00}{00}{00}{00}}\kern1mm%
\tenset{{00}{00}{00}{11}{10}}{{01}{00}{00}{11}{11}}%
\or 
\tenset{{00}{00}{00}{00}{11}}{{00}{11}{01}{00}{10}}\kern1mm%
\tenset{{00}{00}{00}{00}{10}}{{00}{00}{00}{00}{00}}\kern1mm%
\tenset{{10}{00}{00}{11}{00}}{{00}{00}{00}{00}{10}}\kern1mm%
\tenset{{00}{01}{00}{11}{11}}{{11}{00}{00}{11}{11}}%
\or 
\tenset{{00}{00}{00}{00}{11}}{{00}{00}{00}{00}{00}}\kern1mm%
\tenset{{00}{00}{00}{00}{00}}{{00}{00}{00}{00}{00}}\kern1mm%
\tenset{{00}{00}{00}{11}{00}}{{00}{00}{00}{00}{00}}\kern1mm%
\tenset{{00}{01}{00}{11}{00}}{{00}{00}{00}{00}{11}}%
\or 
\tenset{{00}{00}{00}{00}{11}}{{00}{00}{00}{00}{00}}\kern1mm%
\tenset{{00}{00}{00}{00}{00}}{{00}{00}{00}{00}{00}}\kern1mm%
\tenset{{00}{00}{00}{11}{00}}{{00}{00}{00}{00}{00}}\kern1mm%
\tenset{{00}{01}{00}{11}{00}}{{00}{00}{00}{00}{11}}%
\or 
\tenset{{00}{00}{00}{00}{00}}{{00}{00}{00}{00}{00}}\kern1mm%
\tenset{{00}{00}{00}{00}{00}}{{00}{00}{00}{00}{00}}\kern1mm%
\tenset{{00}{00}{00}{00}{00}}{{00}{00}{00}{00}{00}}\kern1mm%
\tenset{{00}{00}{00}{11}{00}}{{00}{00}{00}{00}{11}}%
\fi}}}
\setlength{\tabcolsep}{1.85pt}\renewcommand{\arraystretch}{1.12}
\setlength{\aboverulesep}{1.55pt}\setlength{\belowrulesep}{1.55pt}
\renewcommand{\arraystretch}{1.07}\begin{tabular*}{\linewidth}{@{\extracolsep{\fill}}lccccccccc@{}}\toprule
\textbf{(a) Fast-RUA} & \multicolumn{4}{c}{Failed attempts} & \multicolumn{4}{c}{Both succeed, method $\to$ Fast-RUA} & Outcomes by task ID (0--9) \\
\cmidrule(lr){2-5}\cmidrule(lr){6-9}\cmidrule(l){10-10}
\textbf{Method} & Failed & Total (s) & Steps & Calls & $J$ & Wall (s) & Steps & Calls & \taskgroups \\
\midrule
OpenVLA-OFT & 7 & 140.5 & 311.4 & 39.14 & 66 & \pair{11.48}{113.15} & \pair{146.1}{179.7} & \pair{18.64}{7.76} & \taskmarks{1} \\
Fast-WAM & 2 & 57.4 & 260.0 & 26.00 & 70 & \pair{17.35}{111.82} & \pair{151.5}{178.2} & \pair{15.56}{7.69} & \taskmarks{2} \\
SPAR-9B & 6 & 2559.5 & 289.7 & 57.67 & 67 & \pair{98.38}{110.23} & \pair{146.9}{178.0} & \pair{20.42}{7.57} & \taskmarks{3} \\
AsyncRUA-9B & 3 & 2525.9 & 283.3 & 101.00 & 68 & \pair{215.71}{112.04} & \pair{147.0}{179.8} & \pair{41.15}{7.66} & \taskmarks{4} \\
TurboRUA-4B & 18 & 13028.0 & 315.8 & 24.11 & 59 & \pair{210.09}{105.19} & \pair{156.6}{175.3} & \pair{11.58}{7.29} & \taskmarks{5} \\
Rehearse-4B & 11 & 573.3 & 370.3 & 36.36 & 66 & \pair{18.75}{105.09} & \pair{156.9}{172.9} & \pair{13.09}{7.24} & \taskmarks{6} \\
Datum-4B-SFT & 29 & 3887.8 & 407.6 & 36.66 & 51 & \pair{38.75}{98.46} & \pair{139.3}{153.5} & \pair{10.22}{6.96} & \taskmarks{7} \\
Datum-4B-RL & 14 & 1813.1 & 408.9 & 35.79 & 65 & \pair{42.46}{105.44} & \pair{145.9}{171.8} & \pair{11.31}{7.32} & \taskmarks{8} \\
Fast-RUA-4B-SFT & 22 & 3140.0 & 349.0 & 17.05 & 58 & \pair{46.73}{100.63} & \pair{174.0}{168.9} & \pair{7.29}{7.02} & \taskmarks{9} \\
Fast-RUA & 9 & 3749.0 & 404.2 & 21.11 & \textemdash & \textemdash & \textemdash & \textemdash & \taskmarks{10} \\
Fast-RUA$^{\star}$ & 9 & 1841.9 & 400.6 & 21.11 & 71 & \pair{55.77}{111.25} & \pair{176.5}{177.8} & \pair{7.52}{7.65} & \taskmarks{11} \\
\textbf{Instant-RUA} & 4 & 1260.0 & 511.2 & 29.50 & 71 & \pair{7.20}{111.25} & \pair{162.1}{177.8} & \pair{0.55}{7.65} & \taskmarks{12} \\
\bottomrule\end{tabular*}\par\smallskip\noindent
\begin{tabular*}{\linewidth}{@{\extracolsep{\fill}}lcccccccc@{}}\toprule
\textbf{(b) Instant-RUA} & \multicolumn{4}{c}{Instant-RUA minus reference over 80 starts} & \multicolumn{4}{c}{Both succeed, reference $\to$ Instant-RUA} \\
\cmidrule(lr){2-5}\cmidrule(lr){6-9}
\textbf{Reference} & Wins & Losses & $\Delta$ (pp) & 95\% interval & $J$ & Wall (s) & Steps & Calls \\
\midrule
OpenVLA-OFT & 6 & 3 & +3.75 & [-3.75, 11.25] & 70 & \pair{11.61}{7.37} & \pair{147.5}{167.2} & \pair{18.83}{0.56} \\
Fast-WAM & 2 & 4 & -2.50 & [-10.00, 3.75] & 74 & \pair{17.47}{7.12} & \pair{152.5}{166.1} & \pair{15.66}{0.53} \\
SPAR-9B & 5 & 3 & +2.50 & [-5.00, 10.00] & 71 & \pair{101.03}{7.31} & \pair{149.3}{166.3} & \pair{20.79}{0.55} \\
AsyncRUA-9B & 3 & 4 & -1.25 & [-10.00, 6.25] & 73 & \pair{226.65}{7.23} & \pair{151.6}{169.4} & \pair{42.47}{0.53} \\
TurboRUA-4B & 14 & 0 & +17.50 & [8.75, 27.50] & 62 & \pair{211.23}{6.71} & \pair{159.5}{162.9} & \pair{11.65}{0.50} \\
Rehearse-4B & 9 & 2 & +8.75 & [0.00, 20.00] & 67 & \pair{19.00}{7.48} & \pair{159.1}{161.9} & \pair{13.27}{0.58} \\
Datum-4B-SFT & 25 & 0 & +31.25 & [20.00, 42.50] & 51 & \pair{38.75}{7.31} & \pair{139.3}{140.8} & \pair{10.22}{0.59} \\
Datum-4B-RL & 10 & 0 & +12.50 & [3.75, 22.50] & 66 & \pair{43.77}{7.50} & \pair{151.3}{159.8} & \pair{11.67}{0.59} \\
Fast-RUA-4B-SFT & 18 & 0 & +22.50 & [12.50, 33.75] & 58 & \pair{46.73}{6.77} & \pair{174.0}{155.4} & \pair{7.29}{0.53} \\
Fast-RUA & 5 & 0 & +6.25 & [0.00, 13.75] & 71 & \pair{111.25}{7.20} & \pair{177.8}{162.1} & \pair{7.65}{0.55} \\
Fast-RUA$^{\star}$ & 5 & 0 & +6.25 & [0.00, 13.75] & 71 & \pair{55.77}{7.20} & \pair{176.5}{162.1} & \pair{7.52}{0.55} \\
\bottomrule\end{tabular*}\endgroup

\end{evidencetable}

\begin{evidencefigure}
\includegraphics[width=483.6943pt,height=215.95526pt]{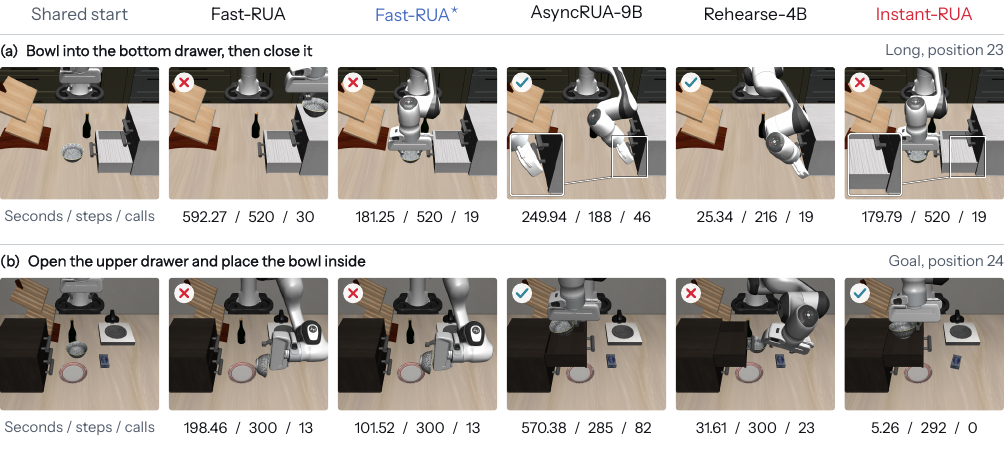}
\captionof{figure}{\textbf{Two drawer tasks with different outcomes.} Each row shows the shared start and final views with seconds, steps and calls. Insets show the bottom drawer. In (a), \ours{} repeats the failed \suppFast{} trajectory. In (b), it succeeds without a language model reply. Rehearse shows the opposite pattern. AsyncRUA solves both.}
\label{fig:alternatives}
\end{evidencefigure}

\clearpage
\section{Two-Arm Manipulation in Isaac Sim 5.1}
\label{app:dojo}

\begin{evidencefigure}
\includegraphics[width=484.43333pt,height=195.69614pt]{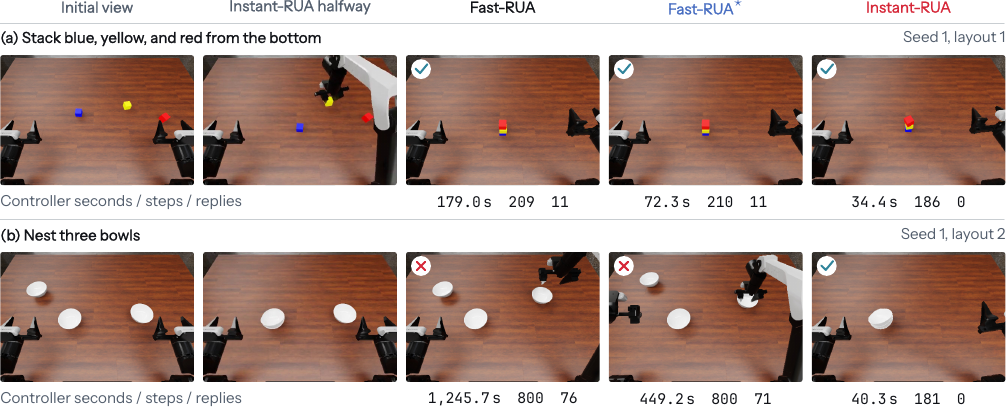}
\captionof{figure}{\textbf{RoboDojo with two ARX X5 arms.} The first two views show the start and midpoint of the Instant-RUA recording. The last three show each agent's final head-camera view. Checks indicate task success.}
\label{fig:dojo}
\end{evidencefigure}

\begin{evidencetable}{tab:dojo}{\textbf{RoboDojo pilot} \citep{chen2026robodojo}. Control includes sensing, inference and execution. Total adds reset and recording. Cost charges failures. Direct requires no reply. W/L gives exclusive wins and losses for Instant-RUA. Arrows point to Instant-RUA.}
\begingroup\smtable
\begin{tabular*}{\linewidth}{@{\extracolsep{\fill}}llcccccccccc@{}}
\toprule
&&\multicolumn{2}{c}{Completions}&\multicolumn{4}{c}{Mean over all attempts}&\multicolumn{2}{c}{Failures}&\multicolumn{2}{c}{Cost (s)}\\
\cmidrule(lr){3-4}\cmidrule(lr){5-8}\cmidrule(lr){9-10}\cmidrule(l){11-12}
Task & Policy & Solved & Direct & Control (s) & Total (s) & Steps & Calls & $n$ & Total (s) & Control & Total\\
\midrule
Blocks & Fast-RUA & 6/6 & \na & 211.50 & 226.25 & 202.2 & 12.67 & 0 & 0.0 & 211.50 & 226.25 \\
 & \suppFast{} & 6/6 & \na & 77.92 & 92.28 & 212.2 & 12.50 & 0 & 0.0 & 77.92 & 92.28 \\
 & Instant-RUA & 6/6 & 5 & 44.78 & 57.81 & 179.2 & 2.17 & 0 & 0.0 & 44.78 & 57.81 \\
\midrule
Bowls & Fast-RUA & 1/3 & \na & 1,272.30 & 1,285.15 & 705.7 & 71.67 & 2 & 2,574.0 & 3,816.89 & 3,855.45 \\
 & \suppFast{} & 0/3 & \na & 560.63 & 574.21 & 800.0 & 74.67 & 3 & 1,722.6 & \na & \na \\
 & Instant-RUA & 2/3 & 1 & 224.60 & 255.10 & 401.7 & 29.33 & 1 & 532.1 & 336.90 & 382.65 \\
\bottomrule\end{tabular*}
\par\vspace{3pt}
\begin{tabular*}{\linewidth}{@{\extracolsep{\fill}}llcccccccc@{}}
\toprule
&&\multicolumn{2}{c}{Outcomes}&\multicolumn{4}{c}{Means on aligned shared successes}&\multicolumn{2}{c}{Speedup}\\
\cmidrule(lr){3-4}\cmidrule(lr){5-8}\cmidrule(l){9-10}
Task & Reference & W/L & $J$ & Control (s) & Total (s) & Steps & Calls & Control & Total\\
\midrule
Blocks & Fast-RUA & 0/0 & 6 & \pair{211.50}{44.78} & \pair{226.25}{57.81} & \pair{202.2}{179.2} & \pair{12.67}{2.17} & 4.72\ct{} & 3.91\ct{} \\
 & \suppFast{} & 0/0 & 6 & \pair{77.92}{44.78} & \pair{92.28}{57.81} & \pair{212.2}{179.2} & \pair{12.50}{2.17} & 1.74\ct{} & 1.60\ct{} \\
\midrule
Bowls & Fast-RUA & 2/1 & 0 & \na & \na & \na & \na & \na & \na \\
 & \suppFast{} & 2/0 & 0 & \na & \na & \na & \na & \na & \na \\
\bottomrule\end{tabular*}\endgroup

\end{evidencetable}

\paragraph{Evaluation.}
After development at seed 0, we rotate policy order across three layouts per wave. Budgets are 100 replies, 5,400\,s (soft) and 400 or 800 commands at 25\,Hz. Both arms must return near home. The skills use each object's nominal dimensions to fit cubes or rims in RGB images.

\paragraph{Where execution differs.}
On bowls at seed 1, Instant-RUA defers before motion and solves layout 0 in recovery. Only Fast-RUA solves layout 1. Our skill solves layout 2 in 181 steps. At seed 2, layout 0 we observe 34 consecutive repeated queries by Fast-RUA without motion (803\,s, post hoc).

\paragraph{Alignment and clocks.}
We omit wave four (bowls, seed 2). Only Instant-RUA solved layouts 0 and 1. Both baselines failed layout 2 and our run missed the cutoff.
Layouts and prompts match, joints within $10^{-5}$.
Across 81 view pairs, absolute channel errors peak at 6.26/255 in mean and 28.0 at p99. Only these pairs exceed 4 or 30 and lose timing eligibility (seed/layout): bowls 1/1, right wrist (F--I, F--F$^\star$). F and I denote Fast-RUA and Instant-RUA.
We audit logs without physics replay.

Policy and simulator share one L20C. RoboCasa shares SAM3.

\clearpage
\section{Six Visits with an Initially Empty Library}
\label{app:online}
\begingroup
\setlength{\parskip}{4pt}
\paragraph{Unit of evaluation.}
We start each of 24 variants with an empty library. Within a variant we randomize the order of six distinct placements once. Each method runs from a fresh reset on the same policy device, using the same released agent and step limits as in Section~\ref{sec:eval}. The six permutations of method order occur once each per variant. Memory never crosses variants, even for identical instructions. The three policies share no trajectories.

\begin{evidencetable}{tab:onlinevisits}{\textbf{What did the robot retrieve?} Each row counts 24 online attempts. First and later identify the visit that supplied the chosen program. Image and top-down identify the selected view. Handoffs count matches followed by language assistance. Seconds and steps sum all attempts, including failures. Request time is part of elapsed time.}
\begingroup\smtable\renewcommand{\arraystretch}{1.16}
\begin{tabular*}{\linewidth}{@{\extracolsep{\fill}}lccccccccccc@{}}
\toprule
& &\multicolumn{2}{c}{Source visit}&\multicolumn{2}{c}{Matching view}&\multicolumn{2}{c}{Outcome}&\multicolumn{4}{c}{Execution across all attempts}\\
\cmidrule(lr){3-4}\cmidrule(lr){5-6}\cmidrule(lr){7-8}\cmidrule(l){9-12}
Visit & Matches & First & Later & Image & Top-down & Handoffs & Solved & Elapsed (s) & Request (s) & Steps & Calls\\
\midrule
1&0&0&0&0&0&0&23&1,233.50&1,037.83&3,492&171\\
2&23&23&0&15&8&0&23&215.74&77.79&3,590&15\\
3&23&14&9&13&10&1&23&256.44&117.97&3,527&19\\
4&23&10&13&16&7&0&23&265.87&125.51&3,436&16\\
5&23&9&14&11&12&1&23&297.88&156.65&3,651&24\\
6&23&3&20&13&10&1&22&358.63&215.39&3,637&33\\
\midrule
\smash{\rlap{\color{bluewash}\rule[-3.3pt]{\linewidth}{10.8pt}}}\textbf{All}&115&59&56&68&47&3&137&2,628.06&1,731.14&21,333&278\\
\bottomrule
\end{tabular*}\endgroup
\end{evidencetable}

\paragraph{Placement selection and audit.}
Before execution, we fixed the eligible non-Long variants with six available placements. Standard LIBERO uses Object 1 and 5, Spatial 2 and 7, Goal 0 and 9, each at placements 3--8. PRO uses the object and swap variants of tasks 1, 5 and 8 in each suite at placements 38--43. These indices can recur on other tasks. No task--placement key, state or initial camera fingerprint matched our retained history, including 2,676 training and validation records. The tasks themselves were familiar. We verified two raw and two encoded views per start and replayed 63,752 control steps in 432 trials with identical verdicts.

\paragraph{What the online controller stores.}
Each success contributes the executed motion, contact patches and its episode identifier. We sort candidates by $r_R$ or $r_F$ (Appendix~\ref{app:controller}) and take the first valid transfer. Ties favor image matches, then earlier visits. It never reads the full controller's library. All 137 successes compiled. The robot finishes without a call on 57 of 59 matches to the first program and 55 of 56 matches to subsequent programs. Across all visits, memory reads and checks take 2.45\,s, feature extraction and matching 13.23\,s, and outcome checks and writes 4.23\,s. These times are included.

\begin{evidencetable}{tab:onlinegroup}{\textbf{Paired results by task family.} Both references have the same success counts. Speed ratios divide the indicated agent's mean time by online time on \textit{J} shared successes. The final column counts failures in both methods' seconds per success.}
\begingroup\smtable
\begin{tabular*}{\linewidth}{@{\extracolsep{\fill}}lccccccc@{}}
\toprule
Suite & \textit{N} & Reference solved & Online solved & \textit{J} & vs.\ Fast-RUA & vs.\ \suppFast{} & Cost ratio vs.\ \suppFast{}\\
\midrule
Object &48&48&47&47&7.84\ct{}&3.98\ct{}&3.40\ct{}\\
Spatial &48&48&48&48&7.20\ct{}&3.73\ct{}&3.73\ct{}\\
Goal &48&42&42&42&6.49\ct{}&3.36\ct{}&2.00\ct{}\\
\bottomrule
\end{tabular*}\endgroup
\end{evidencetable}

\paragraph{Failure costs and timing boundaries.}
Failures consume 1,621.04\,s for Fast-RUA, 758.73\,s for \suppFast{} and 852.36\,s online. We stop both reference clocks at controller return. Reading their logs afterward adds 4.42 and 0.72\,s in total, excluded here. The online clock includes reading back outcomes to update memory. We exclude only shared startup, simulator warm-up and the independent replay audit.

\paragraph{Why seven trials fail.}
Goal Swap 1 never yields an example. Each method exhausts 300 steps in all six placements. This costs the online policy 741\,s. The remaining loss occurs on Object 1 at placement 5. On the sixth visit a transferred grasp lands 21.8\,mm short. The references also stop early, but change pitch from $90^\circ$ to $80^\circ$ before closing. The online controller closes immediately and misses. When the agent takes over, 73 of 280 steps are gone. Recovery exhausts the rest.

\paragraph{Uncertainty.}
We resample the 13 base tasks within suites with all variants and visits together. Against \suppFast{}, the 95\% intervals are $[-1.92,0.00]$ percentage points for success and $[2.12,3.74]$ for cost ratio. One order per stream and one discordant outcome cannot establish equal reliability. We did not test Long tasks in this experiment.
\endgroup

\clearpage
\section{What Do Retrieval and Learning Each Contribute?}
\label{app:routing}

Both experiments rotate policies after warm-up on the same device per start and retain recovery.

\begin{evidencetable}{tab:routingci}{\textbf{Restoring a route.} Gains, steps saved and ratios above one favor Instant-RUA. $W/L$ gives exclusive wins and losses. Wall and steps use $J$ shared successes. Intervals use 10,000 resamples of base tasks within suites.}
\begingroup\tableface\setlength{\tabcolsep}{2pt}\renewcommand{\arraystretch}{1.12}
\begin{tabular*}{\linewidth}{@{\extracolsep{\fill}}llccccccc@{}}\toprule
Population & Reference & $N$ & $J$ & $W/L$ & Success gain (pp) & Wall ratio & Cost ratio & Steps saved\\\midrule
All & No library & 128 & 116 & 2/2 & $0.00\ [-3.03,3.03]$ & $3.58\ [2.17,7.30]$ & $1.72\ [1.37,2.34]$ & $3.87\ [1.76,6.33]$\\
 & No skills & 128 & 113 & 5/1 & $3.12\ [-0.83,8.65]$ & $1.51\ [0.98,2.79]$ & $1.24\ [1.02,1.72]$ & $4.50\ [0.70,8.31]$\\
\addlinespace[2pt]
Standard & No library & 80 & 76 & 0/0 & $0.00\ [0.00,0.00]$ & $4.59\ [2.73,9.43]$ & $2.08\ [1.44,5.88]$ & $5.25\ [2.12,8.71]$\\
 & No skills & 80 & 71 & 5/0 & $6.25\ [0.00,13.75]$ & $1.65\ [0.97,3.13]$ & $1.59\ [1.14,3.68]$ & $4.31\ [1.36,7.61]$\\
\addlinespace[2pt]
PRO & No library & 48 & 40 & 2/2 & $0.00\ [-8.33,8.33]$ & $2.46\ [1.40,6.73]$ & $1.50\ [1.09,2.02]$ & $1.25\ [-0.02,2.74]$\\
 & No skills & 48 & 42 & 0/1 & $-2.08\ [-6.25,0.00]$ & $1.35\ [0.93,3.02]$ & $0.99\ [0.83,1.22]$ & $4.83\ [-0.12,9.33]$\\
\bottomrule\end{tabular*}\endgroup

\end{evidencetable}

All five policies solve the same 20 reserved starts. All 640 replays agree. The speedup over \suppFast{} repeats at 6.12\ct{}. Retrieval cuts 31.22 to 8.71\,s and 3.94 to 0.77 replies on 116 pairs.

\begin{evidencetable}{tab:factorial}{\textbf{Isolating the data and the selector.} A second experiment with seven policies. Short and Reject count selected shortcuts and declined offers. W/L counts wins and losses for Instant-RUA (last row). All but the text agents share skills.}
\begingroup\smtable\renewcommand{\arraystretch}{1.10}
\begin{tabular*}{\linewidth}{@{\extracolsep{\fill}}lccccccccccc@{}}
\toprule
 &\multicolumn{4}{c}{128 repeated starts}&\multicolumn{2}{c}{All failures}&\multicolumn{1}{c}{Cost}&\multicolumn{3}{c}{108 common successes}&\\
\cmidrule(lr){2-5}\cmidrule(lr){6-7}\cmidrule(lr){8-8}\cmidrule(lr){9-11}
Policy & Solve & Direct & Short & Reject & $n$ & Total (s) & s/solve & Wall (s) & Steps & Calls & W/L \\
\midrule
Fast-RUA & 114 & \na & \na & \na & 14 & 10,493.1 & 200.49 & 109.33 & 176.2 & 7.49 & 7/3 \\
\suppFast{} & 113 & \na & \na & \na & 15 & 4,710.0 & 96.18 & 54.73 & 175.0 & 7.37 & 8/3 \\
No library & 118 & 55 & \na & \na & 10 & 4,162.0 & 66.85 & 32.32 & 166.8 & 4.08 & 2/2 \\
\midrule
Original, Match & 116 & 106 & 0 & 0 & 12 & 2,985.7 & 33.76 & 8.27 & 165.5 & 0.71 & 3/1 \\
Original, Utility & 118 & 107 & 19 & 3 & 10 & 2,842.5 & 32.64 & 8.23 & 164.1 & 0.71 & 1/1 \\
\addlinespace[1.5pt]
Expanded, Match & 117 & 106 & 0 & 0 & 11 & 3,224.7 & 35.79 & 8.28 & 164.0 & 0.71 & 2/1 \\
\textbf{Expanded, Utility} & 118 & 107 & 21 & 3 & 10 & 3,562.4 & 38.77 & 8.30 & 162.7 & 0.71 & \na \\
\bottomrule\end{tabular*}\endgroup

\end{evidencetable}

\paragraph{Data or ranking?}
Feedback expands 149 image and 166 metric programs to 361 and 382. Match favors original paths on ties. Utility may shorten or decline. Of 58 offers in 20 tasks, Match and Utility solve 51 and 53 before expansion, 52 and 53 after. Original Match shares 50 of our 52 direct gains over No library and adds one.

\paragraph{What costs more?}
On 115 pairs vs.\ Original Match we save 2.57 steps $[1.07,4.51]$ and add $0.035$\,s $[-0.015,0.086]$. Success changes by $+1.56$ points $[-1.56,5.15]$ and cost by $+5.02$\,s $[-7.29,22.88]$. One Long 8 loss adds 939\,s. Only omitting this task flips the cost gap ($-3.41$\,s). All 896 replays agree.

\begin{evidencefigure}
\resizebox{.94\linewidth}{!}{\includegraphics[width=490.11693pt,height=112.10324pt]{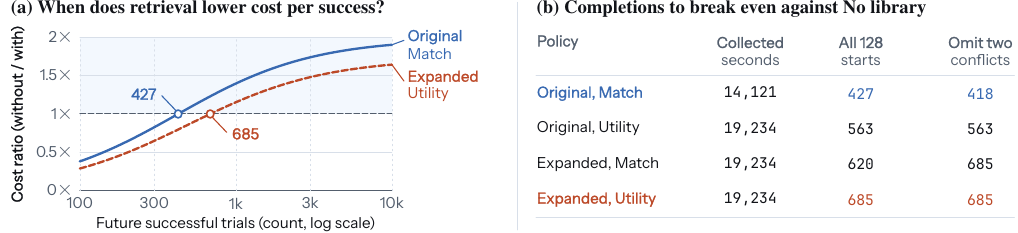}}
\captionof{figure}{\textbf{Paying for retrieval.} Divide cost per success without a library by cost including collection. The original library charges teacher episodes. Learning or expanding adds 5,113 feedback seconds. We exclude engineering, fitting and validation. The last column omits two starts with a conflicting goal.}
\label{fig:parity}
\end{evidencefigure}

With original data, Utility repays learning after 4,567 completions vs.\ Match (11,736 without conflicts). After expansion it costs 2.99\,s extra per success, or saves 0.015\,s excluding conflicts.

\paragraph{Stricter gates (post hoc).}
We substitute No library traces for new refusals, omitting unknown check times. All 13 observed pre-motion switches match its actions. Raising 0.15 to 0.40 admits 54/58 vs.\ 55. One failure turns into a success at similar cost (38.78\,s). At 0.85 we admit 45 and solve 117 at 49.72\,s.

\clearpage
\section{Selection, Shortening and Recovery}
\label{app:recovery64}
\begingroup\renewcommand{\smtable}{\tableface\setlength{\tabcolsep}{2pt}\renewcommand{\arraystretch}{1.105}}

We rotate policy order at standard placement 1 and PRO placement 30. All 576 replays agree.

\begin{evidencetable}{tab:recoverycost}{\textbf{Nine complete policies.} Direct successes need no reply. Failure columns give count and means. Cost charges all 64 attempts. The right block restricts to the same 28 offers after skill checks, including two rejections.}
\begingroup\smtable
\begin{tabular*}{\linewidth}{@{\extracolsep{\fill}}lcccccccccccc@{}}
\toprule
 & \multicolumn{4}{c}{Successes} & \multicolumn{4}{c}{Failures} & & \multicolumn{3}{c}{28 offers}\\
\cmidrule(lr){2-5}\cmidrule(lr){6-9}\cmidrule(lr){11-13}
Policy & Std./40 & PRO/24 & All/64 & Direct & $n$ & Wall (s) & Steps & Calls & Cost (s) & Direct & Final & Cost (s)\\
\midrule
Fast-RUA & 36 & 21 & 57 & \na & 7 & 637.82 & 340.00 & 29.14 & 188.34 & \na & \na & \na\\
\suppFast{} & 34 & 21 & 55 & \na & 9 & 306.50 & 412.22 & 31.44 & 104.30 & \na & \na & \na\\
\midrule
Taught & 37 & 20 & 57 & 48 & 7 & 238.56 & 487.29 & 24.14 & 41.55 & 20 & 23 & 44.42\\
Mean & 36 & 21 & 57 & 50 & 7 & 239.15 & 487.29 & 24.29 & 39.85 & 22 & 23 & 40.24\\
Grasp & 38 & 22 & 60 & 51 & 4 & 348.56 & 517.75 & 33.25 & 34.46 & 23 & 26 & 27.76\\
Local & 38 & 22 & 60 & 53 & 4 & 350.37 & 462.75 & 34.50 & 33.54 & 25 & 26 & 25.83\\
\midrule
Match & 38 & 23 & 61 & 53 & 3 & 424.30 & 517.00 & 39.33 & 31.29 & 25 & 27 & 20.94\\
Success-only & 38 & 22 & 60 & 53 & 4 & 351.13 & 462.75 & 34.50 & 33.68 & 25 & 26 & 25.98\\
\textbf{Instant-RUA} & 38 & 22 & 60 & 53 & 4 & 352.23 & 462.75 & 34.50 & 33.65 & 25 & 26 & 25.84\\
\bottomrule
\end{tabular*}\endgroup
\end{evidencetable}

\paragraph{Comparisons on the follow-up.}
Taught through Local use the unshortened parent. All share the utility gate (26/28). Match favors originals in ties. Against Fast-RUA, Instant-RUA takes 8.91 vs.\ 111.07\,s, 166.54 vs.\ 176.70 steps and 0.77 vs.\ 7.48 calls on 56 pairs. Only nine offers compare rankings on one device.

\subsection{Which Decisions Need Feedback?}
\label{app:gate}

\begin{evidencetable}{tab:gate}{\textbf{Crossing ranking and admission on the 28 offers.} We rerun all six methods on the same device per start. Utility uses Eq.~\ref{eq:reward}. Its gate checks the highest utility regardless of rank. All admits every offer. Wall averages attempts. Cost includes failures. The right block pairs each row with the third.}
\begingroup\smtable
\begin{tabular*}{\linewidth}{@{\extracolsep{\fill}}llcccccccccccc@{}}
\toprule
&&\multicolumn{5}{c}{All 28 offers}&\multicolumn{3}{c}{Failed attempts}&\multicolumn{4}{c}{Shared with Utility under its gate}\\
\cmidrule(lr){3-7}\cmidrule(lr){8-10}\cmidrule(l){11-14}
Rank & Gate & Admit & Direct & Solved & Wall (s) & Cost (s) & $n$ & Sum (s) & Steps & $J$ & Wall (s) & Steps & Calls\\
\midrule
Fast-RUA & \na & \na & \na & 25 & 192.54 & 215.65 & 3 & 2,776.3 & 273.3 & 24 & 106.87 & 170.9 & 7.29 \\
\suppFast{} & \na & \na & \na & 25 & 92.79 & 103.92 & 3 & 1,255.5 & 446.3 & 24 & 54.87 & 174.2 & 7.58 \\
\midrule
Utility & Utility & 26 & 25 & 26 & 23.91 & 25.74 & 2 & 497.0 & 410.0 & 26 & 6.63 & 173.9 & 0.58 \\
Match & Utility & 26 & 25 & 27 & 19.98 & 20.72 & 1 & 362.1 & 520.0 & 26 & 6.67 & 177.0 & 0.58 \\
\midrule
Utility & All & 28 & 26 & 26 & 37.20 & 40.06 & 2 & 960.5 & 199.5 & 26 & 3.12 & 171.9 & 0.00 \\
Match & All & 28 & 25 & 27 & 34.64 & 35.92 & 1 & 823.2 & 99.0 & 26 & 4.63 & 175.9 & 0.23 \\
\bottomrule\end{tabular*}\endgroup

\end{evidencetable}

Across 168 verified replays, changing rank under the same gate changes 22 program prefixes. The control streams agree with the earlier Match and Instant-RUA runs. On 25 shared direct successes, compare Match, the learned choice with shortening undone, and Instant-RUA in order. Total steps fall from 4,344 to 4,339 to 4,262. Changing parent saves 0.20 steps $[-1.39,2.14]$, then shortening saves 3.08 $[1.18,6.04]$. Only Match recovers Goal 5 at placement 30. Neither veto changes a final outcome. One avoids a costly attempt at a contradictory goal. The other skips a successful 3.63\,s program and requires 96.67\,s. Excluding the conflict reverses the gate's cost advantage for Utility (11.81 vs.\ 8.32\,s).

On \emph{different} starts (Table~\ref{tab:replace}c,d), Match preferring shortcuts and admitting all ties Utility at 38/40 but trails 22 vs.\ 23 on PRO at 31. All 204 runs replay. Six policies share 36 no-offer traces.

\begin{evidencetable}{tab:axis}{\textbf{Changing rank at fixed lengths.} Direct successes on 192 repeated starts. We admit the same 143 of 149 offers. Switch counts changed slots, Trace changed control streams. W/L favors Utility. $p_H$ adjusts two base-task sign tests. Arrows point to Utility on $J$ pairs. Intervals resample base tasks. CPU times exclude language recovery.}
\begingroup\smtable
\begin{tabular*}{\linewidth}{@{\extracolsep{\fill}}lcccccccccc@{}}
\toprule
Menu & Match & Utility & Switch & Trace & W/L & $p_H$ & $J$ & Wall (s) & Steps & Step difference [95\% CI]\\
\midrule
Original & 132 & 135 & 87 & 87 & 3/0 & 0.500 & 132 & \pair{3.84}{3.81} & \pair{171.7}{171.0} & $-0.68\ [-1.64,0.37]$\\
Shorten first & 126 & 136 & 93 & 93 & 12/2 & 0.250 & 124 & \pair{3.79}{3.81} & \pair{163.9}{164.6} & $+0.61\ [-0.96,1.99]$\\
\bottomrule\end{tabular*}\endgroup

\end{evidencetable}

All 768 replays agree. Row two shortens the first of up to two paths per frame before ranking. Four tasks give the net gain. On 134 shared successes Utility saves 3.00 steps by shortening.
\endgroup

\clearpage
\section{When Is One Translation Insufficient?}
\label{app:geometry}

\begin{evidencefigure}
\resizebox{.858\linewidth}{!}{\includegraphics[width=484.11429pt,height=286.63116pt]{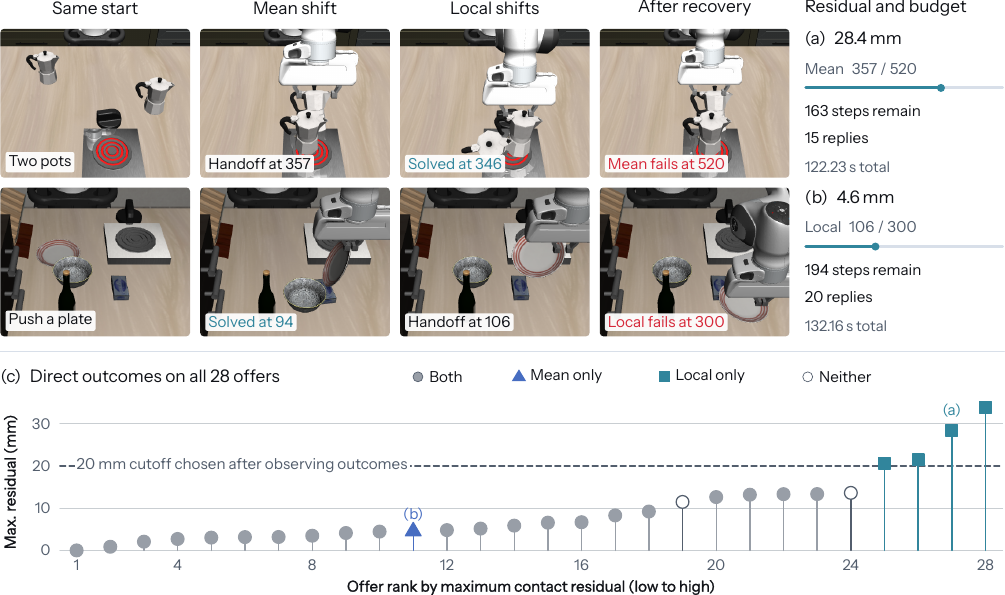}}
\captionof{figure}{\textbf{Direct execution and recovery on the follow-up starts.} Each pair uses one parent program. Columns two and three show the first handoff or success. The fourth shows the failed recovery. Each stem marks one offer before the gate, with hollow markers for the two rejections. The residual is the largest distance of a matched offset from the mean offset.}
\label{fig:residual}
\end{evidencefigure}

\paragraph{Two directions of disagreement.}
For the pots, grasp targets move by $-16.3$ and $+27.5$\,mm along one axis while both releases move by about $+18$\,mm. A common shift of $+11.8$\,mm compromises between them. Local finishes in 5.60 seconds without a reply. For the plate, the discrepancy is small and the plate tilts during the push. Mean finishes in 2.25 seconds. Neither failure enters a paired time ratio.

\paragraph{Choosing a cut.}
Local beats Mean on four of 28 offers and loses once. The wins are all four starts with $D_{\rm max}\geq20$\,mm, spanning three base tasks. We chose the cut after seeing outcomes, then fixed it for the next test. With recovery the gain over Mean is 10.71 points $[-5.26,28.57]$. Local and Grasp finish 26 each, with one exclusive win each.

\begin{evidencetable}{tab:fixedcut}{\textbf{Fixed threshold on 128 confirmation starts.} With skills, shortening and recovery off, 99 starts offer programs in $K$ base tasks. Counts include gate rejections. W/L gives exclusive wins and losses for Local, $J$ mutual successes and $\Delta$ the change in points with a 95\% base-task bootstrap interval.}
\newcommand{\cutrows}{%
Below 20\,mm & 85 & 29 & 84 & 75 & 79 & 81 & 6/0 & 75 & $7.06\ [2.41,12.36]$ & 3/1 & 78 & $2.35\ [-2.04,6.67]$ \\
At least 20\,mm & 14 & 9 & 12 & 3 & 9 & 10 & 7/0 & 3 & $50.00\ [23.53,87.50]$ & 1/0 & 9 & $7.14\ [0.00,28.57]$ \\
\midrule
All offers & 99 & 30 & 96 & 78 & 88 & 91 & 13/0 & 78 & $13.13\ [7.95,18.81]$ & 4/1 & 87 & $3.03\ [-1.08,7.32]$ \\
}

\begingroup\smtable
\begin{tabular*}{\linewidth}{@{\extracolsep{\fill}}lcccccccccccc@{}}
\toprule
& \multicolumn{3}{c}{Library} & \multicolumn{3}{c}{Direct successes} & \multicolumn{3}{c}{Local vs.\ Mean} & \multicolumn{3}{c}{Local vs.\ Grasp}\\
\cmidrule(lr){2-4}\cmidrule(lr){5-7}\cmidrule(lr){8-10}\cmidrule(l){11-13}
Residual & $N$ & $K$ & Admit & Mean & Grasp & Local & W/L & $J$ & $\Delta$ [interval] & W/L & $J$ & $\Delta$ [interval]\\
\midrule
\cutrows
\bottomrule
\end{tabular*}\endgroup
\end{evidencetable}

The cut diagnoses the failure of Mean and never controls execution. On the 14 high-residual offers, six of the seven extra successes over Mean are also solved by Grasp. Above and below the cut, the interval against Grasp includes zero. Base tasks recur across tests.

\subsection{One Demonstration Attempt per LIBERO-90 Task}
\label{app:demonstration}
A teacher at 17 solves 45/90 tasks. We compile 40 examples. At 26, without skills or recovery, Mean solves 33. Local solves 36 by Match, 36 preferring shortcuts and 37 with learned utility. The last figure is 37/90 overall and 37/40 given an example. All 450 trials replay. The only gain over Match is a soup transfer with wording similar to a fitting instruction. At 32--33 we test the 40 covered tasks with recovery (Table~\ref{tab:conditional}).

\clearpage
\section{Which Waypoints Need an Offset?}
\label{app:support}

\paragraph{Holding perception and path fixed.}
On 128 confirmation and 64 follow-up starts we disable skills, shortening and recovery. We share observations, masks, offsets, assignments and repairs. Only horizontal targets change. On 149 offers, 560 of 944 waypoints lie near a grasp or first push, 381 near other contacts. Grasp moves the first set, Local both. Restricting Mean to the same support changes one control stream and no outcome. The learned selector trained on Local.

\begin{evidencetable}{tab:geometry}{\textbf{Library size and translation.} The full library has 361 image and 382 metric programs. First keeps the earliest per instruction and frame (28 and 30). Taught replays the original positions. Shift uses the first grasp offset everywhere. Gains include rejected offers.}
\begingroup\smtable
\begin{tabular*}{\linewidth}{@{\extracolsep{\fill}}lccccccccc@{}}
\toprule
Library & Starts & Offers & Admit & Taught & Shift & Mean & Local & $J$ vs.\ Mean & Local gain vs.\ Mean (pp)\\
\midrule
Full & 192 & 149 & 143 & 113 & 100 & \secondscore{118} & \firstscore{135} & 116 & $11.41\ [5.73,17.89]$\\
First & 192 & 128 & 123 & 75 & 74 & \secondscore{81} & \firstscore{104} & 79 & $17.97\ [8.59,27.63]$\\
\bottomrule
\end{tabular*}\endgroup
\end{evidencetable}

\begin{evidencetable}{tab:anchors}{\textbf{Closest match, all 149 admitted.} Fit one planar rigid transform to the matched contacts. Transform each supported waypoint or shift each neighborhood by its anchor's fitted displacement. Wrist orientation stays fixed. W/L gives Local wins and losses. The last column adjusts two-sided task sign-flip tests by Holm. Steps use 106 common successes.}
\begingroup\smtable
\begin{tabular*}{\linewidth}{@{\extracolsep{\fill}}lcccccccc@{}}
\toprule
Adjustment & Solved & Confirm. & Follow-up & W/L & $J$ & Local gain (pp) & Steps & Adjusted $p$\\
\midrule
Mean & 113 & 76 & 37 & 20/1 & 112 & $12.75\ [7.69,18.25]$ & 156.5 & .0039\\
Rigid, anchors & 117 & 80 & 37 & 16/1 & 116 & $10.07\ [6.36,14.41]$ & 156.9 & .0059\\
Rigid, waypoints & 118 & 82 & 36 & 15/1 & 117 & $9.40\ [5.92,13.56]$ & 156.9 & .0078\\
Grasp & \secondscore{127} & 87 & 40 & 6/1 & 126 & $3.36\ [0.68,6.62]$ & 157.0 & .1250\\
Local & \firstscore{132} & 90 & 42 & \na & \na & \na & 157.3 & \na\\
\bottomrule\end{tabular*}\endgroup
\end{evidencetable}

\paragraph{Which contacts account for these gains?}
All 768 replays agree. At fixed match we correct neither contact class, grasp only, others only or both (115, 127, 117 and 132 successes). The interaction on 149 offers is three successes ($+2.01$ points $[0.00,4.95]$). Only 11 starts in eight tasks have estimated non-grasp shifts of at least 20\,mm. Local vs.\ Grasp wins 3/1 there and 3/0 elsewhere. We vary corrections, not scene positions.

In the seven disagreements we recheck each predicate. On Long-Swap 8 only the second pot misses the cooker, for Local at 23 and Grasp at 30. All four nonzero task effects favor Local ($p=2/16$). On separate starts with shortcuts (Appendix~\ref{app:replays}, PRO at 31), both solve 61/64. We rerun 27/28 offers above 0.15, sharing 37 starts. Only Grasp needs five replies once (4.93 vs.\ 3.31\,s on 27 pairs).

\begin{evidencetable}{tab:contact}{\textbf{Phase assignment with language recovery.} 40 LIBERO-90 tasks at 34--35. Utility ranks both lengths and gates at 0.15. The seven variants take the closest match at fixed length. W/L compares with short Local. The last three columns use 33 shared successes. We replayed all 400 episodes.}
\begingroup\smtable\renewcommand{\arraystretch}{1.035}
\begin{tabular*}{\linewidth}{@{\extracolsep{\fill}}lcccccccccc@{}}
\toprule
Policy & Direct & Solved & W/L & Fail & Total fail (s) & s/success & Total requests & Wall (s) & Steps & Mean calls\\
\midrule
Fast-RUA & \na & 35 & 1/5 & 5 & 4104.3 & 223.36 & 436 & 103.17 & 137.9 & 7.09\\
\suppFast{} & \na & 37 & 1/3 & 3 & 1397.8 & 100.13 & 413 & 54.34 & 138.0 & 7.27\\
\midrule
Utility & 38 & 39 & 1/1 & 1 & 221.8 & 11.55 & 41 & 6.20 & 137.3 & 0.36\\
\midrule
Grasp, short & 35 & 39 & 0/0 & 1 & 290.3 & 19.82 & 75 & 12.15 & 139.9 & 1.06\\
Local, short & 38 & 39 & \na & 1 & 280.7 & 12.91 & 41 & 6.04 & 134.1 & 0.36\\
Segment, short & 37 & 38 & 0/1 & 2 & 390.6 & 15.98 & 54 & 6.02 & 134.8 & 0.36\\
Blend, short & 38 & 39 & 0/0 & 1 & 278.5 & 12.86 & 41 & 6.04 & 134.2 & 0.36\\
\midrule
Local, original & 36 & 37 & 0/2 & 3 & 523.2 & 19.97 & 76 & 6.07 & 137.4 & 0.36\\
Segment, original & 37 & 38 & 0/1 & 2 & 432.1 & 17.31 & 65 & 6.07 & 138.2 & 0.36\\
Blend, original & 37 & 39 & 1/1 & 1 & 244.5 & 13.53 & 52 & 6.11 & 138.3 & 0.36\\
\bottomrule\end{tabular*}\endgroup
\end{evidencetable}
\paragraph{Assigning offsets by progress.}
Segment uses the closest contact along the demonstrated 3D path. Blend interpolates adjacent offsets by arc length. We preserve the offset at each contact and copy source identities through shortening. Compared with Local, Segment and Blend change 3 and 4 target paths after shortening versus 3 and 38 before it.
The planned comparison of short Local with short Grasp gives $+7.50$ points $[0.00,17.50]$ directly and $+0.00$ after recovery (40 agreements, no noninferiority inference). The cost ratio is $1.54\,[1.02,4.18]$.
On 37 paired successes, \suppFast{} and Utility take 62.35 and 5.92\,s. We exclude 41,046 seconds for the 90 teacher attempts.
Of 400 runs in wave two, 398 ran and replayed. On task 83 at 35, original Blend and short Local missed the cutoff. Six others fell back before motion and repeated the same 600-step failure as \suppFast{}. We exclude the wave as planned.

\clearpage
\section{Accounting for Inference, Motion and Demonstrations}
\label{app:clock}
\begingroup
\setlength{\parskip}{3pt}
\captionsetup{skip=3pt}
\begin{evidencetable}{tab:offline}{\textbf{Offline effort.} Seconds sum worker clocks. Of 1,560 fitting slots, 1,313 yield executable candidates, 1,156 successful.}
\begingroup%
\tableface%
\rmfamily\color{black}\setlength{\tabcolsep}{2.1pt}\renewcommand{\arraystretch}{1.06}%
\setlength{\aboverulesep}{.73pt}\setlength{\belowrulesep}{.80pt}%
\setlength{\cmidrulekern}{1.9pt}\setlength{\cmidrulewidth}{.32pt}%
\renewcommand{\pair}[2]{\textnormal{\textcolor{black}{#1}}\kern.15em\textnormal{\textcolor{black}{$\rightarrow$}}\kern.15em{#2}}%
\begin{tabular*}{\linewidth}{@{\extracolsep{\fill}\hskip\tabcolsep}lccccccc}
\arrayrulecolor{black}\toprule[.60pt]\arrayrulecolor{greyRule}
\textcolor{ink}{\textbf{Source}} & \textcolor{ink}{\textbf{Tasks}} & \textcolor{ink}{\textbf{Starts}} & \textcolor{ink}{\textbf{Slots}} & \textcolor{ink}{\textbf{OK}} & \textcolor{ink}{\textbf{Calls}} & \textcolor{ink}{\textbf{Steps}} & \textcolor{ink}{\textbf{Seconds}} \\
\arrayrulecolor{black}\midrule[.38pt]\arrayrulecolor{greyRule}
LIBERO demonstrations & 32 & 128 & 128 & 119 & 1025 & 24,349 & 10,255 \\
Teacher calibration & 52 & 52 & 52 & 47 & 469 & 10,828 & 3,867 \\
Selection feedback & 52 & 260 & 1560 & 1156 & 0 & 222,677 & 5,113 \\
Selection validation & 52 & 156 & 936 & 667 & 0 & 130,895 & 3,012 \\
LIBERO-90 subset & 16 & 32 & 64 & 48 & 988 & 16,117 & 14,580 \\
Additional 74 tasks & 74 & 74 & 148 & 73 & 3132 & 51,643 & 50,492 \\
90-task validation & 90 & 90 & 270 & 207 & 0 & 30,716 & 704 \\
\arrayrulecolor{black}\bottomrule[.6pt]
\end{tabular*}%
\arrayrulecolor{black}\endgroup%

\end{evidencetable}
\begin{evidencetable}{tab:costs}{\textbf{Relative to \suppFast{}.} Counts use $|J|$ shared successes. Q is the fraction of time spent on requests. SAM counts are means. Warm charges full shared warm-up to both agents (\Warm\ct{} pooled). All includes failures in time per success.}
\begingroup%
\tableface%
\rmfamily\color{black}\setlength{\tabcolsep}{2.1pt}\renewcommand{\arraystretch}{1.06}%
\setlength{\aboverulesep}{.73pt}\setlength{\belowrulesep}{.80pt}%
\setlength{\cmidrulekern}{1.9pt}\setlength{\cmidrulewidth}{.32pt}%
\renewcommand{\pair}[2]{\textnormal{\textcolor{black}{#1}}\kern.15em\textnormal{\textcolor{black}{$\rightarrow$}}\kern.15em{#2}}%
\begin{tabular*}{\linewidth}{@{\extracolsep{\fill}\hskip\tabcolsep}lcccccccccc}
\arrayrulecolor{black}\toprule[.60pt]\arrayrulecolor{greyRule}
\multicolumn{1}{c}{\textcolor{black}{\textbf{}}} & \multicolumn{5}{c}{\textcolor{black}{\textbf{Counts on mutual successes}}} & \multicolumn{3}{c}{\textcolor{black}{\textbf{Requests and tools}}} & \multicolumn{2}{c}{\textcolor{black}{\textbf{Time ratios}}} \\
\cmidrule(lr){2-6}\cmidrule(lr){7-9}\cmidrule(lr){10-11}
\textcolor{ink}{\textbf{Group}} & \textcolor{ink}{\textbf{$|J|$}} & \textcolor{ink}{\textbf{$\geq5\ct$}} & \textcolor{ink}{\textbf{Slower}} & \textcolor{ink}{\textbf{Fewer steps}} & \textcolor{ink}{\textbf{Any reply}} & \textcolor{ink}{\textbf{Fast$^\star$ Q\%}} & \textcolor{ink}{\textbf{Instant Q\%}} & \textcolor{ink}{\textbf{SAM calls}} & \textcolor{ink}{\textbf{Warm}} & \textcolor{ink}{\textbf{All}} \\
\arrayrulecolor{black}\midrule[.38pt]\arrayrulecolor{greyRule}
LIBERO & 106 & 99 & 3 & 82 & 7 & 84.9 & 48.0 & \pair{11.3}{0.7} & 5.72\ct{} & 3.16\ct{} \\
LIBERO-PRO & 60 & 51 & 7 & 35 & 9 & 84.5 & 63.1 & \pair{11.5}{1.7} & 3.96\ct{} & 2.30\ct{} \\
LIBERO-90 & 24 & 24 & 0 & 13 & 0 & 86.5 & 0.0 & \pair{10.7}{0.0} & 7.91\ct{} & 65.57\ct{} \\
robosuite & 49 & 48 & 0 & 49 & 0 & 83.3 & 0.0 & \pair{6.6}{0.0} & 9.46\ct{} & 25.74\ct{} \\
MimicGen & 48 & 44 & 0 & 48 & 4 & 83.1 & 28.1 & \pair{17.6}{0.6} & 8.64\ct{} & 11.10\ct{} \\
Meta-World & 14 & 14 & 0 & 14 & 0 & 76.4 & 0.0 & \pair{10.4}{0.0} & 9.94\ct{} & 69.67\ct{} \\
\arrayrulecolor{black}\bottomrule[.6pt]
\end{tabular*}%
\arrayrulecolor{black}\endgroup%

\end{evidencetable}
\begin{evidencetable}{tab:clock}{\textbf{Faster requests on shared successes.} Control s gives motion duration for \suppFast{} and \ours{}. Wall uses measured time. Cutoff gives the largest request acceleration retaining 5\ct{} for each group. PRO starts below 5\ct{}.}
\begingroup%
\footnotesize%
\rmfamily\color{black}\setlength{\tabcolsep}{2.1pt}\renewcommand{\arraystretch}{1.06}%
\setlength{\aboverulesep}{.73pt}\setlength{\belowrulesep}{.80pt}%
\setlength{\cmidrulekern}{1.9pt}\setlength{\cmidrulewidth}{.32pt}%
\renewcommand{\pair}[2]{\textnormal{\textcolor{black}{#1}}\kern.15em\textnormal{\textcolor{black}{$\rightarrow$}}\kern.15em{#2}}%
\begin{tabular*}{\linewidth}{@{\extracolsep{\fill}\hskip\tabcolsep}lcccccccc}
\arrayrulecolor{black}\toprule[.60pt]\arrayrulecolor{greyRule}
\multicolumn{2}{c}{\textcolor{black}{\textbf{}}} & \multicolumn{5}{c}{\textcolor{black}{\textbf{Scaling request time}}} & \multicolumn{2}{c}{\textcolor{black}{\textbf{Motion assumptions}}} \\
\cmidrule(lr){3-7}\cmidrule(lr){8-9}
\textcolor{ink}{\textbf{Group}} & \textcolor{ink}{\textbf{Control s}} & \textcolor{ink}{\textbf{Wall}} & \textcolor{ink}{\textbf{$2\ct$}} & \textcolor{ink}{\textbf{$4\ct$}} & \textcolor{ink}{\textbf{Free}} & \textcolor{ink}{\textbf{Cutoff}} & \textcolor{ink}{\textbf{Paced}} & \textcolor{ink}{\textbf{Bounds}} \\
\arrayrulecolor{black}\midrule[.38pt]\arrayrulecolor{greyRule}
LIBERO & \pair{8.77}{8.04} & 8.05\ct{} & 6.10\ct{} & 4.57\ct{} & 2.33\ct{} & 3.20\ct{} & 4.94\ct{} & [3.74, 5.66] \\
LIBERO-PRO & \pair{8.48}{8.13} & \textcolor{accent}{\textbf{4.81\ct{}}} & 4.06\ct{} & 3.34\ct{} & 2.02\ct{} & \textcolor{accent}{\textbf{Below}} & 3.59\ct{} & [2.79, 4.10] \\
LIBERO-90 & \pair{7.31}{7.13} & 19.02\ct{} & 10.80\ct{} & 6.69\ct{} & 2.58\ct{} & 6.78\ct{} & 7.43\ct{} & [5.33, 8.39] \\
robosuite & \pair{6.75}{4.32} & 14.46\ct{} & 8.44\ct{} & 5.42\ct{} & 2.41\ct{} & 4.65\ct{} & 10.63\ct{} & [6.15, 12.81] \\
MimicGen & \pair{13.02}{8.50} & 11.10\ct{} & 7.55\ct{} & 5.30\ct{} & 2.60\ct{} & 4.54\ct{} & 6.95\ct{} & [4.79, 8.04] \\
Meta-World & \pair{3.92}{3.11} & 14.44\ct{} & 8.93\ct{} & 6.17\ct{} & 3.41\ct{} & 6.94\ct{} & 12.21\ct{} & [5.77, 13.62] \\
\midrule[.35pt]
\textbf{Pooled} & \textbf{\pair{8.72}{7.22}} & \textcolor{black}{\textbf{8.44\ct{}}} & \textbf{6.26\ct{}} & \textbf{4.63\ct{}} & \textbf{2.38\ct{}} & \textbf{3.33\ct{}} & \textbf{5.53\ct{}} & \textbf{[4.01, 6.35]} \\
\arrayrulecolor{black}\bottomrule[.6pt]
\end{tabular*}%
\arrayrulecolor{black}\endgroup%

\end{evidencetable}

\smallskip\begin{evidencefigure}
\includegraphics[width=487.61693pt,height=130.88199pt]{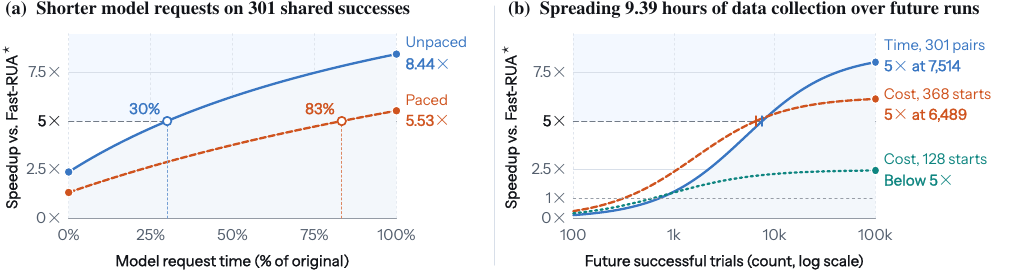}
\captionof{figure}{\textbf{Projections for the prepared library.} (a) Shorten requests for both agents at fixed actions. (b) Charge \TrainC{} hours to \ours{} alone. Time uses shared successes. Cost divides all seconds by successes. Circles and ticks mark the 5\ct{} crossings.}
\label{fig:payoffdetail}
\end{evidencefigure}

\small\textbf{Inference and motion.}
For request time $Q$, remaining time $R$ and retained fraction $s$, use $R+sQ$ per trial. Halving, quartering or removing request time gives \Half{}, \Quarter{} or \NoLLM{}. Pacing replaces $R$ by $\max(R,C)$ for $C=K/f$ with $K$ steps at $f$ Hz (80 on Meta-World, 20 elsewhere). The 5\ct{} thresholds are 30\% and 83\% of request time. At $s=1$, pacing gives \Paced{} overall. On confirmation, time and cost ratios fall to 4.18\ct{} (55.65 vs.\ 13.31\,s) and 2.22\ct{} (97.40 vs.\ 43.82\,s). Replacing unknown simulation time in $[0,R]$ with $C$ gives $[Q+C,Q+R+C]$. Opposite extremes bound the ratio.

\textbf{Collection.}
For $m$ future successes, divide reference time $A$ by $B+L/m$, with $B$ our time and $L$ the collection seconds. For $A>B$ we first break even at $\lceil L/(A-B)\rceil$ successes. We exclude validation, fitting, engineering, startup and replay. The confirmation library costs \TrainB{} hours, adding 16 LIBERO-90 tasks gives \TrainC{} and all 90 give \TrainAll{}. All three curves use \TrainC{} hours (33,814.13\,s). The pooled time ratio reaches parity at \Amortize{} successes and 5\ct{} at \AmortGoal{}. Including failures gives \CostParity{} and \CostFive{} because failures cost the reference more. On 110 confirmation pairs, the first two charges give parity at 421 and 739 successes and 5\ct{} at 9,475 and 16,657. Counting failures gives parity at 336 and 591, or 389 and 643 with validation. The limiting confirmation cost ratio is 2.48\ct{}.
\par\endgroup

\clearpage
\section{Which Tasks Need Language Recovery?}
\label{app:losses}

\begin{evidencefigure}
\resizebox{.752\linewidth}{!}{\includegraphics[width=466.62274pt,height=386.95544pt]{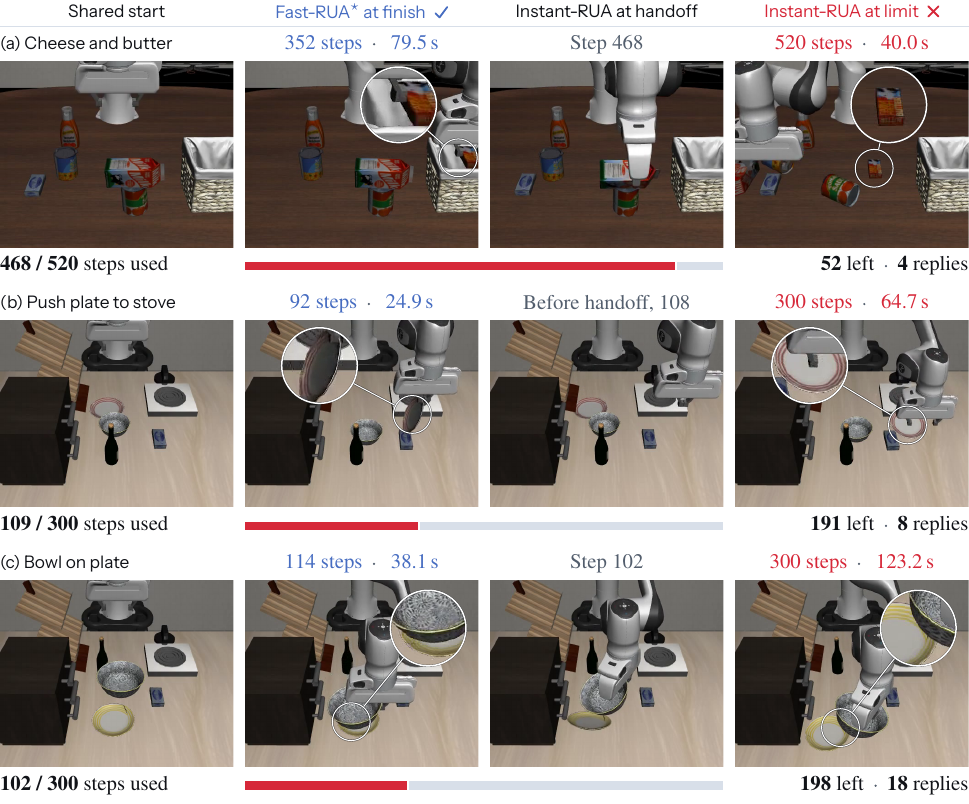}}
\captionof{figure}{\textbf{All three losses to \suppFast{} in the primary study.} All occur at PRO confirmation. Insets magnify by two. Red marks the fraction of steps spent before handoff. Column three shows handoff or the preceding sample in (b).}
\label{fig:pro}
\end{evidencefigure}

In (a) an obstruction leaves 52 steps. In (b) a short push misses. In (c) the skill misreports delivery.

\begin{evidencetable}{tab:handoff}{\textbf{When does the language agent act?} Arrows run from \suppFast{} to Instant-RUA. We group by the latter's first reply. Failure seconds sum across each policy's own failures. Wall, steps and replies average over $J$ paired successes.}
\begingroup\smtable
\begin{tabular*}{\linewidth}{@{\extracolsep{\fill}}lccccccc@{}}
\toprule
First reply & $N$ & Solved & $J$ & Wall (s) & Steps & Replies & Failure seconds\\
\midrule
No reply & 333 & \pair{281}{333} & 281 & \pair{55.14}{3.36} & \pair{185.36}{150.46} & \pair{7.60}{0.00} & \pair{18,311.0}{0.0}\\
Before motion & 19 & \pair{10}{10} & 10 & \pair{55.82}{55.94} & \pair{143.40}{143.40} & \pair{7.70}{7.70} & \pair{3,646.3}{3,646.4}\\
After motion & 16 & \pair{13}{10} & 10 & \pair{55.04}{46.15} & \pair{226.20}{237.90} & \pair{8.00}{5.70} & \pair{1,297.7}{1,656.5}\\
\bottomrule
\end{tabular*}\endgroup
\end{evidencetable}

\label{app:replays}
\begin{evidencetable}{tab:replace}{\textbf{An action policy from reset or after reuse.} Arrows go from direct action prediction to using it for recovery. Cost includes failures. The final three means use $J$ shared successes. Each call provides up to ten controls for Fast-WAM or eight for OpenVLA-OFT.}
\begingroup\smtable\renewcommand{\arraystretch}{1.08}
\begin{tabular*}{\linewidth}{@{\extracolsep{\fill}}llcccccccc@{}}
\toprule
 & & \multicolumn{4}{c}{All attempts} & \multicolumn{4}{c}{Paired completions}\\
\cmidrule(lr){3-6}\cmidrule(l){7-10}
Cohort & Policy & $N$ & Solved & Cost (s) & Failed (s) & $J$ & Wall (s) & Steps & Calls\\
\midrule
(a) LIBERO & Fast-WAM & 80 & \pair{78}{80} & \pair{17.19}{5.12} & \pair{51}{0} & 78 & \pair{16.53}{5.15} & \pair{157.1}{170.4} & \pair{16.14}{2.13}\\
(b) PRO & Fast-WAM & 48 & \pair{20}{37} & \pair{60.93}{12.13} & \pair{877}{283} & 17 & \pair{18.25}{5.88} & \pair{171.1}{175.2} & \pair{17.47}{1.88}\\
\midrule
(c) New LIBERO & Fast-WAM & 40 & \pair{35}{40} & \pair{20.27}{4.98} & \pair{174}{0} & 35 & \pair{15.31}{5.09} & \pair{147.1}{164.1} & \pair{15.26}{2.20}\\
& OpenVLA-OFT & 40 & \pair{36}{40} & \pair{11.38}{4.38} & \pair{86}{0} & 36 & \pair{8.99}{4.48} & \pair{146.1}{172.6} & \pair{18.69}{2.94}\\
(d) New PRO & Fast-WAM & 24 & \pair{11}{21} & \pair{52.99}{7.97} & \pair{416}{95} & 10 & \pair{15.41}{3.46} & \pair{152.7}{163.9} & \pair{15.70}{0.00}\\
& OpenVLA-OFT & 24 & \pair{12}{21} & \pair{28.86}{5.97} & \pair{239}{53} & 11 & \pair{9.16}{3.29} & \pair{147.4}{160.5} & \pair{18.73}{0.00}\\
\bottomrule\end{tabular*}\endgroup
\end{evidencetable}

Fast-WAM repeats all 80 standard trajectories (17.19 vs.\ 18.59\,s per success). Excluding prior runs, we draw 40 of 193 candidates and test PRO at 31. Both action policies recover all four standard handoffs and none of three on PRO. Language recovery finishes 38/40 and 23/24.

\clearpage
\section{Does the Goal Persist After Opening?}
\label{app:post}

\begin{evidencefigure}
\includegraphics[width=480.73584pt,height=138.82123pt]{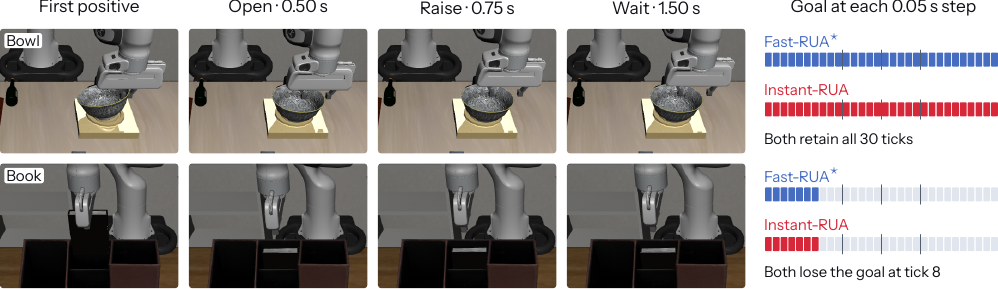}
\captionof{figure}{\textbf{Additional commands after the first success.} Frames show Instant-RUA. Each cell spans 0.05 seconds. Color indicates success and gray indicates failure. Vertical rules mark the end of opening alone, the end of rising and the start of the last half second.}
\label{fig:post}
\end{evidencefigure}

\begin{evidencetable}{tab:post}{\textbf{Sensitivity to the success rule.} Entries count successful starts. Each triplet gives Fast-RUA (F), \suppFast{} (F$^\star$) and Instant-RUA (I). The final block requires every tick in the last 0.5 seconds.}
\begingroup\smtable
\begin{tabular*}{\linewidth}{@{\extracolsep{\fill}}lccccccccccccc@{}}
\toprule
 & & \multicolumn{3}{c}{First success} & \multicolumn{3}{c}{After 1.5 s} & \multicolumn{3}{c}{Every tick} & \multicolumn{3}{c}{Last 0.5 s}\\
\cmidrule(lr){3-5}\cmidrule(lr){6-8}\cmidrule(lr){9-11}\cmidrule(lr){12-14}
Group & $N$ & F & F$^\star$ & I & F & F$^\star$ & I & F & F$^\star$ & I & F & F$^\star$ & I\\
\midrule
LIBERO & 120 & 107 & 106 & 113 & 103 & 102 & 109 & 85 & 85 & 100 & 103 & 102 & 109\\
LIBERO-PRO & 72 & 65 & 63 & 65 & 61 & 61 & 61 & 53 & 54 & 59 & 61 & 61 & 61\\
LIBERO-90 & 32 & 24 & 24 & 32 & 24 & 24 & 31 & 23 & 24 & 31 & 24 & 24 & 31\\
\textbf{LIBERO family} & 224 & 196 & 193 & 210 & 188 & 187 & 201 & 161 & 163 & 190 & \textbf{188} & \textbf{187} & \textbf{201}\\
\midrule
robosuite & 64 & 50 & 49 & 63 & 34 & 33 & 47 & 34 & 32 & 47 & 34 & 33 & 47\\
MimicGen & 48 & 47 & 48 & 48 & 44 & 46 & 48 & 44 & 46 & 48 & 44 & 46 & 48\\
Meta-World & 32 & 14 & 14 & 32 & 14 & 14 & 32 & 14 & 14 & 32 & 14 & 14 & 32\\
\textbf{External} & 144 & 111 & 111 & 143 & 92 & 93 & 127 & 92 & 92 & 127 & \textbf{92} & \textbf{93} & \textbf{127}\\
\bottomrule
\end{tabular*}\endgroup
\end{evidencetable}

\paragraph{Probe.}
We replay 1,104 primary trajectories plus 80 each for SPAR and AsyncRUA. For the 1,115 successes (964, 74 and 77) we open for 1.5 seconds with upward input from 0.50 to 0.75 seconds (Panda 0.2 at 20\,Hz, Sawyer 0.25 at 80\,Hz). Opening defeats Lift for every method. All 16 Instant-RUA Shelf successes persist.

\paragraph{Paired sensitivity.}
Requiring the last half second reduces the gain over \suppFast{} on the LIBERO family from 7.59 to 6.25 points $[1.79,11.61]$. Each retains 61 PRO successes. On the 80 standard confirmation starts, Fast-RUA, \suppFast{}, Instant-RUA, SPAR and AsyncRUA retain 68, 68, 73, 71 and 75. Requiring every tick gives 56, 56, 68, 64 and 63. In separate replays on the same 80 starts, Fast-WAM retains 74 and 64 of 78 successes and OpenVLA-OFT 72 and 65 of 73 (last half second and throughout).

\paragraph{New starts in Table~\ref{tab:replace}.}
On the 40 standard starts, Fast-RUA, \suppFast{} and Instant-RUA retain 34, 34 and 37 successes in the last ten ticks. With Fast-WAM or OpenVLA-OFT recovery, 38 and 39 of the 40 successes persist. On the 24 PRO starts the same five policies retain 19, 20, 21, 19 and 19. Requiring all 30 ticks leaves 16, 16, 19, 17 and 17.

\subsection{Gripper Travel}
\label{app:travel}

Summing translation and jaw motion through \StepsAudited{} commands, mean travel on \Joint{} pairs with \suppFast{} falls from 1.073 to 0.918\,m (14.4\% $[11.1,17.6]$). Jaw travel falls from 91 to 75\,mm. Of \LessMotion{} shorter streams, \ShortBoth{} shorten the path. This omits rotation, force and substep motion.

\paragraph{Overlapping release and withdrawal.}
\label{app:grip}

For paired groceries or mugs we merge release with a rise of at least 25\,mm and lateral motion under 14\,mm, without rotation or later grip commands. Six tasks at 15, 16, 20 and 48 give 24 starts, four seen before. Both variants solve all 24 within 520 actions. Overlap saves \ReleaseStepPct\% of actions \ReleaseInt{} but one switch adds four replies and mean time rises from 8.63 to 10.03 seconds. This skill ablation is separate from Appendix~\ref{app:retime}.

\clearpage
\section{Mobile Manipulation in RoboCasa365}
\label{app:kitchen}

\begin{evidencefigure}
\resizebox{.912\linewidth}{!}{\includegraphics[width=483.6943pt,height=326.63593pt]{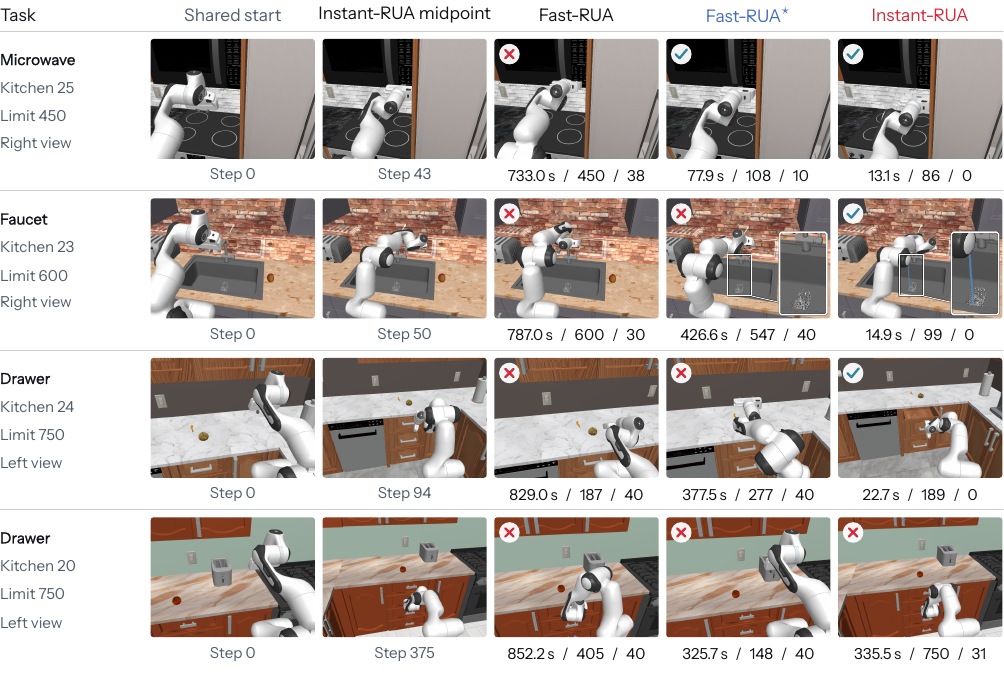}}
\captionof{figure}{\textbf{A press, a sweep and two pulls.} PPU replays with final status, seconds, steps and replies. Insets show the faucet.}
\label{fig:home}
\end{evidencefigure}

\begin{evidencetable}{tab:casa}{\textbf{Task selection in RoboCasa365} \citep{casa}. The top two panels use three fixtures at indices 20--25 and 26--49. The last three use 26--31 on L20C and overlap the second. Direct means Instant-RUA needs no reply. W/L counts its exclusive wins and losses. Arrows point to Instant-RUA on $J$ shared successes.}
\begingroup\smtable\setlength{\tabcolsep}{1.25pt}\renewcommand{\arraystretch}{1.08}
\setlength{\aboverulesep}{1.3pt}\setlength{\belowrulesep}{1.3pt}
\begin{tabular*}{\linewidth}{@{\extracolsep{\fill}}lccccccccccc@{}}
\toprule
 & & \multicolumn{4}{c}{Successes} & \multicolumn{3}{c}{Total seconds on failures} & \multicolumn{3}{c}{All seconds per success}\\
\cmidrule(lr){3-6}\cmidrule(lr){7-9}\cmidrule(lr){10-12}
Panel & $N$ & Fast & Fast$^\star$ & Instant & Direct & Fast & Fast$^\star$ & Instant & Fast & Fast$^\star$ & Instant\\
\midrule
PPU & 18 & 1 & 3 & 13 & 11 & 10,937 & 5,165 & 1,715 & 11,053.9 & 1,810.4 & 161.1 \\
L20C & 72 & 9 & 7 & 31 & 28 & 23,958 & 8,341 & 4,231 & 2,797.3 & 1,236.4 & 153.9 \\
\midrule
First three & 18 & 2 & 2 & 7 & 7 & 7,903 & 2,408 & 1,293 & 4,082.7 & 1,256.9 & 201.0 \\
Other three & 18 & 0 & 0 & 1 & 1 & 6,529 & 2,330 & 2,212 & \na & \na & 2,226.0 \\
\smash{\rlap{\color{bluewash}\rule[-3pt]{\linewidth}{10pt}}}\textbf{All six} & 36 & 2 & 2 & 8 & 8 & 14,431 & 4,738 & 3,506 & 7,347.1 & 2,422.1 & 454.2 \\
\bottomrule\end{tabular*}\par\vspace{2pt}
\begin{tabular*}{\linewidth}{@{\extracolsep{\fill}}llcccccccc@{}}
\toprule
Panel & Reference & W/L & Neither & $J$ & Wall (s) & Steps & Calls & Speedup & Cost ratio\\
\midrule
PPU & Fast-RUA & 12/0 & 5 & 1 & \pair{117.20}{18.87} & \pair{126.0}{215.0} & \pair{8.00}{0.00} & 6.21\ct{} & 68.62\ct{} \\
 & \suppFast{} & 10/0 & 5 & 3 & \pair{88.81}{57.76} & \pair{170.0}{269.3} & \pair{11.00}{5.33} & 1.54\ct{} & 11.24\ct{} \\
\midrule[.33pt]
L20C & Fast-RUA & 27/5 & 36 & 4 & \pair{171.11}{22.17} & \pair{289.2}{162.5} & \pair{12.75}{0.75} & 7.72\ct{} & 18.18\ct{} \\
 & \suppFast{} & 28/4 & 37 & 3 & \pair{46.21}{17.28} & \pair{196.0}{173.3} & \pair{10.00}{1.00} & 2.67\ct{} & 8.03\ct{} \\
\midrule[.33pt]
All six & Fast-RUA & 7/1 & 27 & 1 & \pair{132.77}{13.03} & \pair{185.0}{115.0} & \pair{9.00}{0.00} & 10.19\ct{} & 16.18\ct{} \\
 & \suppFast{} & 7/1 & 27 & 1 & \pair{56.25}{13.03} & \pair{179.0}{115.0} & \pair{9.00}{0.00} & 4.32\ct{} & 5.33\ct{} \\
\bottomrule\end{tabular*}\endgroup

\end{evidencetable}

\paragraph{Protocol.}
We use 0--9 for development and 10--19 for validation. The PandaOmron executes 12D actions at 20\,Hz with 40 replies and 7,200\,s (soft). Microwave, faucet and drawer allow 450, 600 and 750 steps. We include reset and CPU rendering, match three raw and encoded views and replay all 324 trajectories.

\paragraph{Adding omitted fixtures.}
After seeing initial results, we also test kettle, toaster and blender (450, 450 and 900 steps). We keep the controller fixed. Only Instant-RUA closes one toaster door. Five of its eight successes across all six fixtures come from the faucet. The sole shared success is a microwave. Its ratios describe one episode.

\endgroup

\end{document}